%% file: main.tex
\documentclass[10pt,letterpaper,twocolumn]{article}
\usepackage[margin=0.76in,columnsep=0.25in]{geometry}
\usepackage{newtxtext}
\usepackage[hyphens]{url}
\usepackage{graphicx}
\usepackage{natbib}
\usepackage{caption}
\usepackage{amsmath,amssymb,amsfonts}
\usepackage{booktabs,array}
\usepackage{algorithm,algorithmic}
\usepackage{placeins,dblfloatfix}
\usepackage[hidelinks,pdfencoding=auto]{hyperref}
\usepackage{bookmark}
\newtheorem{proposition}{Proposition}
\hypersetup{pdftitle={Collaboration without Representation Alignment: Sparse Prediction Topology Learning for Vertical Graph Views},pdfauthor={Yin-Kuan Liang, Yan Gao, Yang Long},pdfsubject={Extended author manuscript accepted at AAAI-27}}

\newcommand{\method}{\textsc{TA-DVFG}}

\newcommand{\Ec}{\mathcal{E}_c}
\newcommand{\Ni}{\mathcal{N}_i}
\newcommand{\R}{\mathbb{R}}
\newcommand{\BestSingleMovieAUC}{0.7402}
\newcommand{\TADVFGMovieAUC}{0.7516}
\newcommand{\FullMeshMovieAUC}{0.7497}
\newcommand{\AdaptivePairMovieAUC}{0.7510}
\newcommand{\TopKMovieAUC}{0.7487}
\newcommand{\TADVFGMovieCommM}{3.20M}
\newcommand{\FullMeshMovieCommM}{10.00M}
\newcommand{\AdaptivePairMovieCommM}{5.20M}
\newcommand{\TopKMovieCommM}{0.80M}

\title{Collaboration without Representation Alignment: Sparse Prediction Topology Learning for Vertical Graph Views}

\author{Yin-Kuan Liang$^{1}$ \quad Yan Gao$^{2}$ \quad Yang Long$^{1}$\\[0.5em]
\small $^{1}$Durham University \qquad $^{2}$University of Cambridge}
\date{\small Accepted at AAAI-27 --- extended author manuscript}

\begin{document}
\maketitle

\begin{abstract}
AI models increasingly operate as distributed components with different architectures and internal representations. Vertical Federated Graph Learning (VFGL) provides a concrete setting: parties hold private graph views over aligned entities, while existing methods commonly collaborate through intermediate representations. This can be restrictive when independently trained predictors lack compatible latent interfaces. We instead enable collaboration through task-compatible output distributions while keeping internal representations local.

Prediction space determines what can be shared, whereas topology determines which predictors participate and where their predictions can flow. We formulate this problem as sparse peer-to-peer topology learning and propose \emph{Topology-Adaptive Decentralized Vertical Federated Graph Learning} (\method{}). Using held-out validation predictions, an active party evaluates feasible graph extensions by post-consensus deployment performance. At inference, parties exchange class distributions only over selected links and perform reliability-aware consensus.

On ACM Hard, \method{} reaches 85.54\% mean accuracy using 5.2 selected links, compared with 75.52\% for the 105-link Full Mesh. Results across controlled HGB settings and heterogeneous MovieLens predictors further demonstrate a favorable communication--performance trade-off. Direct subset selection remains a lower-cost alternative for active-only aggregation. Peer exchange improves local predictions relative to disabling messages, although direct broadcast and recipient-specific mixtures can yield higher local or joint utility. These results characterize sparse prediction topology as a deployment mechanism for heterogeneous vertical graph-view predictors.
\end{abstract}
\noindent\textbf{Code:} \url{https://github.com/YinKuanL/TA-DVFG}.\looseness=-1

\section{Introduction}

AI models increasingly operate across devices, organizations, and agents while solving the same task with different data, architectures, and representations \citep{zhang2021survey,gao2026flower}. Hospitals may assess aligned patients through clinical, referral, or imaging graphs, while banks use transaction and account-relation views. Such systems may need consortium-level and local predictions.

Vertical Federated Graph Learning (VFGL) provides a concrete setting for this problem \citep{chen2022vfgnn,ni2021fedvgcn}. Parties hold private feature blocks or graph views over aligned entities and seek to collaborate without pooling those data. In a typical active-party setting, one label-holding party produces an aggregate readout, while individual parties may also retain predictions for local use. We refer to these as active-party and party-local deployment, respectively; a joint deployment values both. Entity alignment and a shared task make collaboration possible, but heterogeneous local models make the collaboration interface difficult.

Representative VFGL methods exchange, project, aggregate, or jointly optimize intermediate representations \citep{chen2022vfgnn,ni2021fedvgcn,mai2023verfedgnn,zhang2023glasu}. These approaches typically require compatible hidden dimensions or semantics, or a shared projection and training mechanism. Such assumptions may not hold when predictors are developed independently. One party may use a graph convolutional network, another a heterogeneous graph encoder, and a third a non-graph predictor. Even representations with the same dimension are not necessarily comparable because their coordinates may encode different semantics.\looseness=-1

When parties solve the same task over aligned targets, their output distributions retain common class semantics despite incompatible hidden spaces, providing a natural interface for heterogeneous models \citep{li2019fedmd,lin2020feddf}. We therefore ask: \emph{Can heterogeneous predictors over vertical graph views collaborate through task-level predictions without aligning internal representations?}

Although task-compatible predictions can be exchanged, not every predictor should communicate with every other predictor. Weak or redundant predictors may degrade consensus, while Full Mesh communication incurs unnecessary cost. Moreover, the appropriate collaboration structure depends on the deployment interface. Active-party aggregation may require only a well-chosen subset of predictors, whereas party-local deployment requires useful predictions to reach the parties that consume them. We therefore seek to determine both which predictors should participate and how they should be connected.

We propose \emph{Topology-Adaptive Decentralized Vertical Federated Graph Learning} (\method{}), a validation-assisted sparse topology learner for trained heterogeneous predictors. A label-holding active party uses held-out validation predictions to estimate reliability and evaluates each feasible one-edge extension after rerunning consensus over the tentative graph. The selector adds links under edge-budget and degree constraints, and later additions must improve the validation objective by at least a specified threshold. At inference, parties exchange class distributions only along selected links and perform reliability-aware consensus.

The learned topology can be optimized for active-party, party-local, or joint deployment and may leave weak predictors isolated. Topology selection is performed by the active party, whereas inference communication is peer-to-peer over the learned graph. \method{} operates on trained local predictors and does not prescribe a common encoder, hidden dimension, or training algorithm.

We evaluate the method on controlled HGB-derived settings with useful and weak graph-view predictors and on MovieLens with heterogeneous private views and predictor families.

Our contributions are:
\begin{itemize}

\item We formulate vertical graph-view collaboration through compatible task-level outputs without requiring aligned hidden representations.

\item We propose validation-assisted sparse topology learning that evaluates candidate links by whole-graph post-consensus deployment performance.

\item We support active-party, party-local, and joint objectives and separate participant-selection effects from peer-exchange effects.

\item We identify an interface-dependent boundary: direct subset selection is a strong lower-cost choice for active-only aggregation; peer exchange can improve local predictions, but simpler broadcast and adaptive mixing policies can outperform the proposed fixed-weight selector.

\end{itemize}

\begin{figure*}[t]
\centering
\includegraphics[width=\textwidth]{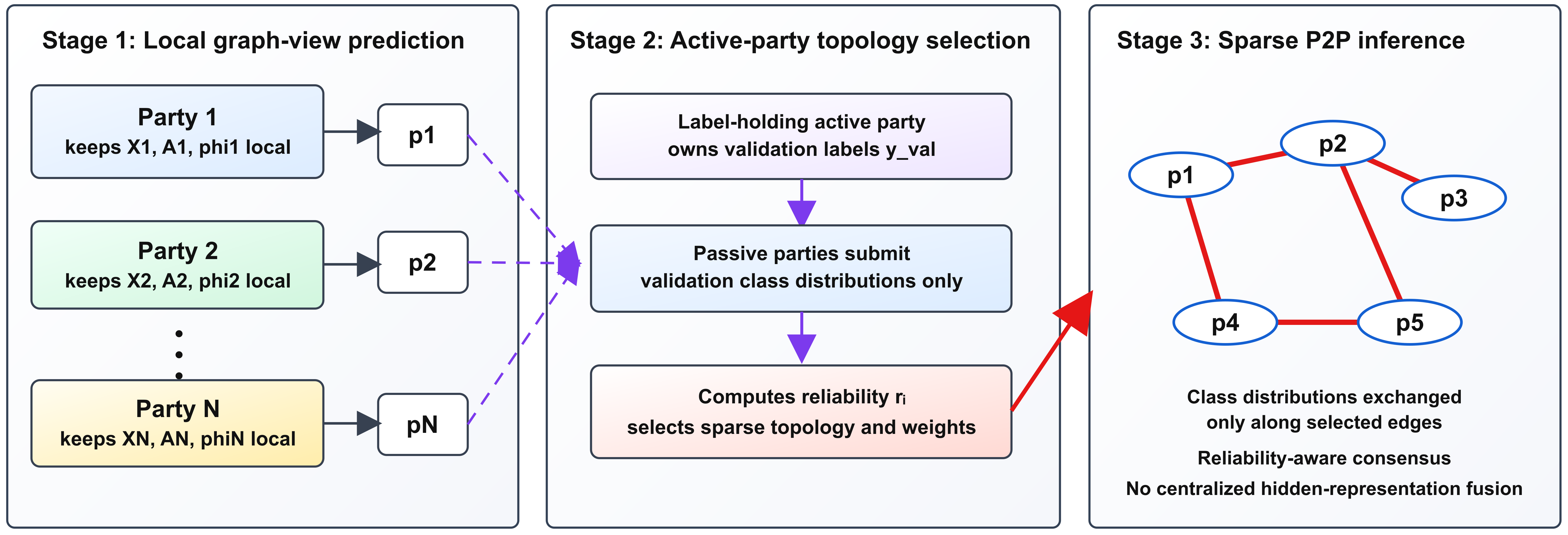}
\caption{Overview of \method{}. Parties keep private graph views and hidden states local, expose task-level predictions for validation-assisted topology selection, and exchange class distributions only over the learned sparse topology at inference.}
\label{fig:overview}
\end{figure*}

\section{Related Work}

\paragraph{Vertical federated graph learning.}
VFGL methods such as VFGNN \citep{chen2022vfgnn}, FedVGCN \citep{ni2021fedvgcn}, VerFedGNN \citep{mai2023verfedgnn}, and GLASU \citep{zhang2023glasu} study how graph information can be combined across vertically partitioned parties. These methods differ in architecture and optimization, and may permit party-specific local encoders, but collaboration is typically coordinated through intermediate representations, shared computation, or jointly optimized fusion mechanisms. Our setting addresses a different interface assumption: local predictors need not expose hidden states that are designed for cross-party combination.

\paragraph{Model-heterogeneous federated learning.}
Model-heterogeneous FL relaxes the requirement that participants use identical models. FedHM \citep{yao2025fedhm} accommodates different model capacities, Flex-VFL \citep{castiglia2024flexvfl} supports heterogeneous vertical participants within a coordinated optimization framework, and VFedMH \citep{wang2023vfedmh} jointly trains multiple heterogeneous models through aggregated embeddings. These approaches make heterogeneous models collaborative by constructing a parameter-, optimization-, or representation-level coordination interface. In contrast, \method{} treats heterogeneous predictors as persistent local components that need not share architectures, hidden dimensions, or latent semantics. Their hidden states are neither aligned nor exchanged; collaboration begins only after each predictor maps its private input to a compatible task-output space.

\paragraph{Prediction-level collaboration.}
FedMD \citep{li2019fedmd}, FedDF \citep{lin2020feddf}, and FedGen \citep{zhu2021fedgen} show that model outputs can mediate collaboration among heterogeneous models. Their primary goal is knowledge transfer, model fusion, or distillation through public data, a server model, or generated knowledge. Test-time collective prediction \citep{mendler2021collective} combines pretrained models without external validation, while \citet{fan2023consensus} uses trust-weighted consensus for distillation. Consensus graphs also support feature-view fusion with representation alignment \citep{ma2023consensus}. Our distinction is validation-guided sparse edge selection under explicit deployment objectives, not prediction consensus itself.

\paragraph{Ensemble selection and expert combination.}
Classical stacking learns a meta-level combiner \citep{wolpert1992stacked}, ensemble selection chooses predictor subsets \citep{caruana2004ensemble}, and mixtures of experts learn gating rules \citep{jacobs1991moe}. \method{} does not claim novelty for predictor selection itself. Instead, it returns a sparse communication graph, scores candidate edges after rerunning whole-graph consensus, and may optimize party-local post-consensus states rather than one centralized ensemble output.

\paragraph{Decentralized and adaptive topology.}
Decentralized optimization exchanges model parameters over a client graph \citep{lian2017dpsgd}; SpreadGNN \citep{he2022spreadgnn} and Lumos \citep{pan2023lumos} study non-vertical federated graph settings, while De-VertiFL \citep{huertas2024devertifl} and semi-decentralized vertical optimization \citep{valdeira2023mtcd} adopt different communication and training interfaces. Adaptive methods cluster or match clients \citep{sattler2020clustered,li2022panm}, while federated graph methods can also construct collaboration graphs \citep{zhong2024spreadfgl,guo2025dfedsst}. LFHE investigates bounded local topology search driven by model representations \citep{liang2026lfhe}, while subsequent scaling analysis examines the interplay between population size, data allocation, and communication capacity \citep{liang2026scaling}. In contrast to training-stage model mixing, \method{} learns inference-stage communication structures among heterogeneous predictors without requiring compatible latent representations. Candidate edges are evaluated through whole-graph prediction consensus under explicit deployment objectives rather than model-space similarity or fixed pairwise scores.

\section{Problem Setup}

Let $\mathcal{P}=\{1,\ldots,N\}$ denote parties that describe the same aligned target set $V$. Party $i$ privately holds
\[
G_i=(V,X_i,A_i),
\]
where $X_i\in\mathbb{R}^{|V|\times d_i}$ is a private feature block and $A_i$ is a private graph or relation view. Its predictor is
\begin{equation}
\begin{aligned}
H_i&=\phi_i(X_i,A_i),\quad Z_i=\psi_i(H_i),\\
P_i&=\operatorname{softmax}(Z_i).
\end{aligned}
\label{eq:local_predictor}
\end{equation}
where $H_i[v]\in\mathcal{H}_i$ is the private representation of target $v$, $Z_i[v]\in\mathbb{R}^{C}$ is its logit vector, and $P_i[v]\in\Delta^C$ is its class distribution, with $\Delta^C=\{p\in\mathbb{R}_{\geq0}^{C}:\mathbf{1}^{\top}p=1\}$. We assume aligned targets, a shared task, and compatible output semantics, but not a common encoder family, hidden dimension, or latent coordinate system. We do not require identical raw-confidence scales for reliability ranking: predictor reliability is estimated from held-out validation performance rather than from raw confidence alone. This weighting is not a per-party calibration procedure.

Let $G_c=(\mathcal{P},E_c)$ be an undirected candidate communication graph. A selected edge set $E\subseteq E_c$ determines which parties can directly exchange predictions, with
\[
\mathcal{N}_i(E)=\{j:(i,j)\in E\}.
\]
Raw inputs, model states, and inference logits remain local; deployment messages are class distributions. The graph need not be connected, allowing unhelpful predictors to remain isolated.

Given topology-validation targets $V_{\mathrm{topo}}$, we seek
\begin{equation}
E^\star=
\arg\max_{\substack{
E\subseteq E_c,\ |E|\le B\\
\deg_E(i)\le d_{\max},\ \forall i
}}
s(E),
\label{eq:topology_objective}
\end{equation}
where $s(E)$ is measured after consensus over the entire topology. Equation~\eqref{eq:topology_objective} defines an ideal constrained optimum; the method returns a feasible greedy approximation $\widehat E$ without a global-optimality claim. The budget $B$ is an upper bound, while $m$ controls only the initial minimum number of links. Test labels are not used for training, topology selection, reliability estimation or checkpoint selection.

\section{Method}

We formalize the three stages illustrated in Figure~\ref{fig:overview}: heterogeneous local prediction, validation-assisted topology learning, and sparse prediction-space deployment.

\paragraph{Reliability-aware consensus.}
Let $\mathcal{M}$ denote the task-level validation metric: classification accuracy for both HGB and MovieLens (test reporting uses ROC-AUC for MovieLens). For each party $i$, the active party estimates validation reliability as
\begin{equation}
r_i =
\mathcal{M}\!\left(
P_i[V_{\mathrm{topo}}],
y_{V_{\mathrm{topo}}}
\right),
\qquad
\bar r_i=\max(r_i,10^{-3}).
\label{eq:reliability}
\end{equation}
Reliability determines message weights but does not directly determine which edges are selected. The implemented reliability exponent is $1.0$. For each non-isolated party, define
\begin{equation}
\alpha_{ij}(E) =
\frac{\bar r_j}
{\sum_{\ell\in\mathcal{N}_i(E)}\bar r_\ell},
\qquad
j\in\mathcal{N}_i(E).
\label{eq:consensus_weight}
\end{equation}
Starting from $P_i^{(0)}=P_i$, the consensus update is
\begin{equation}
P_i^{(k+1)}(E)
=
\eta P_i^{(k)}(E)
+
(1-\eta)
\sum_{j\in\mathcal{N}_i(E)}
\alpha_{ij}(E)P_j^{(k)}(E),
\label{eq:consensus}
\end{equation}
with isolated parties retaining their current predictions. By default, we use $\eta=0.85$ and one consensus step. The same operator is applied to cached validation predictions during topology selection and to class distributions over $\widehat E$ at inference time. Because all exchanged objects lie in $\mathbb{R}^{C}$, consensus remains well defined regardless of the parties' private latent spaces. Implementation details and proofs are provided in the appendix.

\paragraph{Deployment readouts.}
After $K$ consensus steps, party-local deployment directly uses $P_i^{(K)}(E)$. For active-party deployment, define
\[
S(E)=
\begin{cases}
\{i:\deg_E(i)>0\}, & E\neq\varnothing,\\
\mathcal{P}, & E=\varnothing.
\end{cases}
\]
The active party has no additional special term. For $i\in S(E)$, define
\begin{equation}
\begin{aligned}
\omega_i(E)
&=
\bar r_i\bigl(\deg_E(i)+1\bigr)^{1/2},
\\
Q_{\mathrm{active}}(E)
&=
\sum_{i\in S(E)}
\frac{\omega_i(E)}
{\sum_{j\in S(E)}\omega_j(E)}
P_i^{(K)}(E).
\end{aligned}
\label{eq:active_readout}
\end{equation}
Candidate graphs are evaluated by
\begin{align}
s_{\mathrm{active}}(E)
&=
\mathcal{M}\!\left(
Q_{\mathrm{active}}(E)[V_{\mathrm{topo}}],
y_{V_{\mathrm{topo}}}
\right), \\
s_{\mathrm{local}}(E)
&=
\frac{1}{N}
\sum_{i=1}^{N}
\mathcal{M}\!\left(
P_i^{(K)}(E)[V_{\mathrm{topo}}],
y_{V_{\mathrm{topo}}}
\right), \\
s_{\mathrm{joint}}(E)
&=
\lambda s_{\mathrm{active}}(E)
+
(1-\lambda)s_{\mathrm{local}}(E).
\label{eq:deployment_objectives}
\end{align}
These objectives use only held-out topology-validation targets.

\paragraph{Validation-assisted graph selection.}
Starting from $E=\varnothing$, the selector evaluates every feasible one-edge extension $E\cup\{e\}$ that satisfies the edge-budget and degree constraints. Each candidate is scored only after running Eq.~\eqref{eq:consensus} over the entire tentative topology and applying the selected deployment objective defined above. The best candidate edge is
\[
e^\star
=
\arg\max_{e\in\mathcal{F}(E)}
s(E\cup\{e\}).
\]
While fewer than $m$ edges have been selected, the best feasible edge is added unconditionally. Thereafter, it is accepted only if
\[
s(E\cup\{e^\star\})-s(E)\ge\tau.
\]
For $m=0$, no initial edge is forced: the first edge is accepted only if its graph-level validation gain is at least $\tau$, so the selector may return an empty topology. Unlike pairwise matching, \method{} evaluates each feasible candidate edge after inserting it into the current graph, rerunning consensus, and measuring the chosen deployment objective. An edge may therefore be selected even if its endpoints are not highly ranked as a standalone pair. Global Top-$k$, by contrast, selects predictors for centralized aggregation without constructing peer-to-peer communication paths.

\paragraph{Graph-conditioned scoring.}
Edge utility is context dependent: insertion changes consensus, the participant set, and the final readout. Whole-graph rescoring evaluates effects not represented by fixed pairwise scores and, for larger $K$, multi-hop propagation.

\begin{algorithm}[t]
\caption{Validation-Assisted Sparse Topology Learning}
\label{alg:topology}
\begin{algorithmic}[1]
\REQUIRE Validation predictions $\{P_i\}$, labels
$y_{V_{\mathrm{topo}}}$, reliabilities $\{r_i\}$, score $s(\cdot)$,
budget $B$, degree limit $d_{\max}$, minimum links $m$, threshold $\tau$
\STATE $E\leftarrow\emptyset$, $q\leftarrow s(E)$
\WHILE{$|E|<B$}
    \STATE $\mathcal{F}(E)\leftarrow$ feasible one-edge extensions
    \IF{$\mathcal{F}(E)=\emptyset$}
        \STATE \textbf{break}
    \ENDIF
    \FORALL{$e\in\mathcal{F}(E)$}
        \STATE Run $K$-step consensus on $E\cup\{e\}$
        \STATE $q_e\leftarrow s(E\cup\{e\})$
    \ENDFOR
    \STATE $e^\star\leftarrow\arg\max_{e\in\mathcal{F}(E)}q_e$
    \IF{$|E|<m$ or $q_{e^\star}-q\geq\tau$}
        \STATE $E\leftarrow E\cup\{e^\star\}$;
        $q\leftarrow q_{e^\star}$
    \ELSE
        \STATE \textbf{break}
    \ENDIF
\ENDWHILE
\RETURN $\widehat E\leftarrow E$
\end{algorithmic}
\end{algorithm}

\paragraph{Selection complexity.}
At most $B$ edges are accepted; at most $O((B+1)|E_c|)$ extensions are scored. A candidate $E'$ costs $O((K+1)(N+|E'|)|V_{\mathrm{topo}}|C)$ for consensus and accuracy readouts with cached predictions. Deployment payload instead scales with $|\widehat E|$; candidate scoring is the measured bottleneck. No approximation ratio is established.

\paragraph{Basic properties.}
The consensus operator in Eq.~\eqref{eq:consensus} is row-stochastic. It therefore preserves valid class distributions, remains independent of private latent spaces, and limits inference-time influence to $K$ graph hops, conditional on fixed topology and weights. The greedy selector is feasible by construction and terminates after at most $B$ accepted edge additions. Proofs and the sparse communication bound are in Appendix~\ref{app:proofs}.

\paragraph{Protocol and communication boundary.}
\method{} operates on trained local predictors. Topology selection uses held-out validation distributions, while inference exchanges post-softmax distributions only over selected links. In the stricter label-location variant, passive parties send train-node logits and receive logit-space gradients; this separates direct label access but provides no confidentiality guarantee. For $M$ targets and $K$ steps, sparse peer exchange costs $2|\widehat E|KMC$ scalars, versus $N(N-1)KMC$ for Full Mesh. Active-readout totals add $|S(\widehat E)|MC$ consumed scalars (including host-local use); party-local readout does not. Validation collection and selector computation are separate costs. Payload is modeled, not measured network traffic.

\section{Experiments}
\label{sec:experiments}

\begin{table*}[!t]
\centering
\footnotesize
\setlength{\tabcolsep}{3.1pt}
\caption{HGB Test@BestVal accuracy (\%, mean $\pm$ SD; five seeds). Global Top-$k$ is centralized; other rows are P2P. Bold marks the best P2P mean; the full 13-method matrix is in the appendix.}
\label{tab:hgb-main}
\begin{tabular}{lcccccc}
\toprule
Method & ACM Main & ACM Hard & DBLP Main & DBLP Hard & IMDB Main & IMDB Hard \\
\midrule
Global Top-$k$ (centralized)
& $89.82\pm1.01$
& $85.50\pm2.78$
& $91.43\pm0.65$
& $90.57\pm1.04$
& $39.27\pm0.87$
& $30.44\pm0.92$ \\
\midrule
Full Mesh
& $85.96\pm2.30$
& $75.52\pm5.04$
& $90.86\pm0.49$
& $88.01\pm1.45$
& $28.49\pm0.77$
& $29.03\pm1.33$ \\

Adaptive Pairwise
& $86.56\pm2.46$
& $76.41\pm4.57$
& $90.96\pm0.52$
& $87.91\pm1.34$
& $28.71\pm0.59$
& $29.19\pm1.30$ \\

Adaptive Complementarity
& $85.86\pm1.77$
& $76.74\pm5.19$
& $90.69\pm0.53$
& $87.32\pm1.60$
& $28.51\pm0.89$
& $28.87\pm1.18$ \\

\method{}
& $\mathbf{89.52\pm1.71}$
& $\mathbf{85.54\pm2.91}$
& $\mathbf{91.50\pm1.37}$
& $\mathbf{90.25\pm1.14}$
& $\mathbf{38.65\pm0.86}$
& $\mathbf{30.08\pm0.97}$ \\
\bottomrule
\end{tabular}
\end{table*}

We evaluate sparse topology (Q1), heterogeneous predictors (Q2), mechanism (Q3), deployment objectives (Q4), and latent-fusion references (Q5).

\paragraph{Protocol.}
We use two complementary evaluation tracks. The controlled track comprises 15-party HGB-derived ACM, DBLP, and IMDB settings \citep{lv2021hgb} and is designed to isolate topology-selection behavior under known mixtures of useful and weak predictors. Useful parties use dataset-specific relation or KNN graph views. For each weak/noisy party, the private feature rows are permuted using a seed-specific permutation, zero-mean Gaussian noise of scale $1.0$ is added, and the private graph is replaced by an independently sampled random graph with degree $4$. The aligned targets, labels, and train/validation/test split remain unchanged. Main contains six useful and nine weak/noisy parties, whereas Hard contains three useful and twelve weak/noisy parties. Party identities are reshuffled independently for each seed, and all methods use the same cached local-prediction trajectories.

The second track uses GroupLens MovieLens 1M \citep{harper2015movielens} to evaluate explicitly heterogeneous predictor interfaces on real data. Targets are observed rating rows: ratings $\geq 4$ are positive, ratings $1$--$3$ are negative, and unobserved user--item pairs are not introduced as negatives. Rows are ordered by \texttt{(timestamp, user\_id, movie\_id)} and split chronologically into 70\%/10\%/20\% train, validation, and test partitions. All predictors, preprocessing statistics, and fitted features are estimated from the training partition only. Five parties use distinct private views and predictor families; the resulting setting is a constructed heterogeneous interface over real data, not a naturally occurring five-organization federation. Controlled 15-party Main and Hard variants additionally introduce weak predictors. All experiments use seeds 42--46. HGB reports Test@BestVal accuracy, while MovieLens reports ROC-AUC.

Global Top-$k$ is a centralized prediction-selection reference. Ring, Random, Expander, Adaptive Pairwise, Adaptive Complementarity, and Full Mesh provide fixed, adaptive, and dense P2P comparisons. Best Single is included as the no-collaboration reference for MovieLens under the same chronological split. The appendix reports the complete fixed, communication-matched, adaptive, and centralized comparison; any post-hoc matched envelope is treated only as a diagnostic.\looseness=-1

Unless otherwise stated, HGB uses $K=1$, $B=15$, $d_{\max}=2$, $m=5$, $\tau=0.001$, and refreshes every 20 epochs; Global Top-$k$ uses $k=5$. MovieLens-5 uses $(B,m,k)=(6,2,2)$ and MovieLens-15 uses $(15,5,5)$; both use $d_{\max}=2$, $\tau=0$, $K=1$, $\eta=0.85$, one final cached state and one refresh. The selector does not back-propagate into local predictors. Validation labels are used for reliability estimation, topology scoring, and validation-based epoch selection, while test labels are reserved for final evaluation. Full configuration and provenance audits are provided in the appendix.\looseness=-1

\paragraph{Controlled HGB results.}
Table~\ref{tab:hgb-main} shows that \method{} consistently achieves the highest mean accuracy among the P2P methods in this historical active-readout suite across all six settings, selecting 5.0--5.8 of 105 possible links. These comparisons favor whole-graph scoring within the original protocol; they do not establish superiority under other objectives. Global Top-$k$ remains a strong centralized reference, achieving a higher mean in four settings, but it performs participant selection for centralized aggregation and does not construct peer communication paths. The two methods therefore address different deployment interfaces. Complete baseline comparisons are reported in the appendix.

The IMDB results further highlight the importance of selective collaboration. Non-selective methods remain near 28--29\%, whereas Global Top-$k$ and \method{} improve sharply on IMDB Main by excluding weak predictors from the effective collaboration set. \method{} achieves this selection benefit while retaining a sparse peer topology, thereby combining predictor filtering with peer-to-peer deployment.

\begin{table}[!t]
\centering
\footnotesize
\setlength{\tabcolsep}{2pt}
\caption{Joint deployment under the strict active-party label-location protocol ($\lambda=0.25$; mean $\pm$ SD; TA = \method{}). \method{} achieves higher mean active and party-local accuracy than Full Mesh using 5--6 of 105 links and over 94\% less peer payload (thousands of scalars).}
\label{tab:joint-deployment}
\begin{tabular}{llrrrr}
\toprule
Data & Method & Active & Local & Links & Peer \\
\midrule
ACM & Mesh
& $76.14\pm4.98$ & $43.07\pm0.89$ & 105.0 & 1905.8 \\
ACM & TA
& $\mathbf{86.43\pm1.95}$ & $\mathbf{43.94\pm0.33}$
& \textbf{5.0} & \textbf{90.8} \\
\midrule
DBLP & Mesh
& $87.44\pm1.74$ & $37.73\pm0.45$ & 105.0 & 3407.9 \\
DBLP & TA
& $\mathbf{90.15\pm1.38}$ & $\mathbf{38.45\pm0.42}$
& \textbf{6.0} & \textbf{194.7} \\
\bottomrule
\end{tabular}
\end{table}

\paragraph{Joint deployment and communication.}
Table~\ref{tab:joint-deployment} evaluates the stricter setting in which one label-holding active party requires an aggregate prediction while the other parties also consume their post-consensus outputs. Sparse joint deployment improves both active and party-local mean accuracy over Full Mesh while sharply reducing peer communication. The local improvement shows a benefit over dense peer exchange; it does not exclude direct delivery of a centralized aggregate or simpler peer policies.

\begin{table*}[!t]
\centering
\small
\caption{MovieLens results over seeds 42--46. Panel A compares ROC-AUC (mean $\pm$ sample SD) and total inference communication for five heterogeneous predictors: \method{} achieves the highest mean AUC with 3.20M inference-payload scalars, 68.0\% fewer than Full Mesh. Panel B adds weak predictors in controlled 15-party Main and Hard settings, where \method{} retains the highest mean AUC with only about five of 105 possible links.}
\label{tab:movielens-main}
\begin{minipage}[t]{0.43\textwidth}
\centering
\emph{Panel A: five parties}\par\smallskip
\begin{tabular}{lrr}
\toprule
Method & AUC & Total comm. \\
\midrule
Best Single & $\BestSingleMovieAUC\pm0.0051$ & 0 \\
Global Top-$k$ & $\TopKMovieAUC\pm0.0017$ & \TopKMovieCommM \\
Adaptive Pairwise & $\AdaptivePairMovieAUC\pm0.0006$ & \AdaptivePairMovieCommM \\
Full Mesh & $\FullMeshMovieAUC\pm0.0007$ & \FullMeshMovieCommM \\
\method{} & $\mathbf{\TADVFGMovieAUC\pm0.0010}$ & \TADVFGMovieCommM \\
\bottomrule
\end{tabular}
\end{minipage}
\hfill
\begin{minipage}[t]{0.53\textwidth}
\centering
\emph{Panel B: fifteen-party stress settings}\par\smallskip
\begin{tabular}{lrrrr}
\toprule
Method & Main AUC & Links & Hard AUC & Links \\
\midrule
Adaptive Pairwise & 0.7460 & 14.6 & 0.7440 & 14.2 \\
Full Mesh & 0.7457 & 105.0 & 0.7435 & 105.0 \\
\method{} & \textbf{0.7516} & \textbf{5.2} & \textbf{0.7498} & \textbf{5.0} \\
\bottomrule
\end{tabular}
\end{minipage}
\end{table*}

\paragraph{MovieLens heterogeneous-predictor evaluation.}
The five MF, MLP and KNN+MLP predictors span distinct private views and standalone quality, yet share output semantics without latent projection.

Table~\ref{tab:movielens-main} shows that \method{} uses 38.5\% less payload than Adaptive Pairwise, and 68.0\% less than Full Mesh. The paired AUC differences are 0.00066 (95\% $t$ CI $[-.00075,.00207]$) and 0.00191 ($[.00038,.00343]$), respectively; exact signed-rank $p=.3125/.0625$. Margins are small and exploratory, not evidence of a general accuracy advantage. MovieLens-5 averages 2.4 links and 3.2 readout contributors ($MC=400{,}084$), giving 1.92M peer + 1.28M readout scalars versus Full Mesh's 8.00M + 2.00M. Under controlled 15-party weak-predictor stress, \method{} also achieves higher mean AUC than the P2P comparisons with a much sparser graph in these controlled weak-predictor settings.

\paragraph{Prediction-space topology versus latent fusion.}
We directly test whether access to hidden states and a learned shared projection can replace prediction-space topology learning. All methods use the same frozen local predictors within each seed, isolating the collaboration interface from local-model variation. All-party Project-and-Mean achieves $59.41\pm1.51\%$, while validation-based party selection raises latent fusion to $77.10\pm0.93\%$. Under the same predictors, \method{} reaches $85.60\pm1.16\%$, outperforming the selected latent-fusion baseline by 8.50 percentage points (95\% CI $[6.54,10.47]$, $p=2.76\times10^{-4}$; win/tie/loss: 5/0/0).

A useful-party-only latent oracle reaches $88.93\pm0.94\%$, showing that latent fusion becomes effective when the useful parties are known in advance. The central difficulty is therefore not latent capacity alone, but selecting and combining useful collaborators without oracle party identities. \method{} addresses this problem using only task-level outputs while producing a sparse peer-to-peer deployment topology.

\begin{table*}[t]
\centering\footnotesize
\setlength{\tabcolsep}{3pt}
\caption{Strict-label common-ceiling replay (45 blocks, five seeds). Target utility (\%, mean $\pm$ sample SD); achieved mean blocks in parentheses. A permits unrestricted coordinator access; B constrains the union of direct links. Local and joint scores are distinct objectives.}
\label{tab:closure-main}
\begin{tabular}{llrrrr}
\toprule
 & & \multicolumn{2}{c}{ACM Hard} & \multicolumn{2}{c}{DBLP Hard} \\
\cmidrule(lr){3-4}\cmidrule(lr){5-6}
Protocol & Method & Local & Joint & Local & Joint \\
\midrule
A & \method{} & $44.02\pm0.45\;(13.6)$ & $65.47\pm1.41\;(15.2)$ & $39.33\pm0.60\;(16.4)$ & $64.07\pm1.01\;(18.2)$ \\
 & Best Neighbor & $43.99\pm0.42\;(10.0)$ & $65.26\pm0.88\;(17.6)$ & $38.66\pm0.57\;(6.0)$ & $63.96\pm0.99\;(10.0)$ \\
 & BN + Mix & $52.19\pm2.47\;(8.0)$ & $68.15\pm2.07\;(12.8)$ & $46.07\pm0.58\;(6.0)$ & $67.63\pm1.07\;(10.0)$ \\
 & Top-Rel. broadcast & $87.48\pm2.18\;(17.8)$ & $87.48\pm2.18\;(17.8)$ & $90.17\pm1.29\;(18.6)$ & $90.17\pm1.29\;(18.6)$ \\
\midrule
B & \method{} & $44.02\pm0.45\;(13.6)$ & $65.51\pm1.03\;(14.0)$ & $39.33\pm0.60\;(16.4)$ & $63.36\pm1.02\;(14.0)$ \\
 & Best Neighbor & $43.99\pm0.42\;(10.0)$ & $65.39\pm1.21\;(10.0)$ & $38.66\pm0.57\;(6.0)$ & $64.04\pm0.87\;(10.0)$ \\
 & BN + Mix & $52.19\pm2.47\;(8.0)$ & $67.18\pm1.43\;(10.0)$ & $46.07\pm0.58\;(6.0)$ & $67.55\pm1.10\;(10.0)$ \\
 & Top-Rel. broadcast & $51.28\pm1.52\;(4.0)$ & $67.90\pm1.25\;(5.8)$ & $45.95\pm0.55\;(4.8)$ & $67.70\pm1.08\;(4.4)$ \\
\bottomrule
\end{tabular}
\end{table*}

\paragraph{Mechanism and deployment analysis.}
The historical local objective selects more links than the active objective (6.6 versus 5.0 on ACM Hard; 7.6 versus 5.2 on DBLP Hard). A same-state intervention holds predictors, participants, topology and weights fixed: disabling messages changes active accuracy by at most 0.20 points, but reduces all-party local accuracy by 1.85/2.67 points (paired 95\% $t$ CIs $[1.11,2.59]/[2.24,3.10]$; connected-party gains 4.79/7.16 points). At fixed state, membership and degrees, learned graphs exceed the mean of 20 degree-preserving rewirings by 0.90/0.77 points for the strict-label local objective (CIs $[.35,1.45]/[.49,1.04]$); joint intervals include zero. These are exchange and structure diagnostics, not comparisons against broadcast.

\paragraph{Simpler matched-capacity alternatives.}
On five strict-label ACM/DBLP Hard seeds, the follow-up separates reliability and policy fitting from checkpoint selection using stratified validation halves. It fixes 15 parties, $B=15$, $d_{\max}=3$, $K=1$, $\eta=.85$, and tests ten common inference ceilings from 0 to 45 blocks ($MC$ scalars each). Each method selects its own checkpoint; test evaluation follows the validation lock. Protocol A allows unrestricted coordinator access; B limits the union of peer, collection and delivery links to 15 links and degree three at every party, including the coordinator. Local deployment omits aggregate collection; joint uses $\lambda=.5$. Empty deployment uses the standalone host, while the historical selector retains its all-party empty-state scoring anchor. Peer edges cost two blocks, collection and delivery one per contributor or recipient. Self-use is charged logically. All 15 local predictions count, including unserved parties.

Best Neighbor selects each recipient's best positive-gain neighbor at fixed weight .15; BN+Mix searches weights $\{0,.25,.5,.75,1\}$, with zero abstaining. Proposals enter a gain-ranked feasible undirected graph. Central broadcast chooses reliability-ranked or greedy contributor prefixes and positive-gain recipients; the mixture variant also selects recipient weights. Table~\ref{tab:closure-main} shows the loose ceiling. All three unrestricted broadcast variants exceed \method{} in mean target utility at every positive ceiling. Under B, the host can directly reach at most three other parties, yet partial broadcast still exceeds \method{} in mean joint utility. BN+Mix improves local accuracy by 8.17/6.74 points (95\% $t$ CIs $[5.52,10.82]/[5.88,7.59]$) with 41.2/63.4\% fewer mean blocks, and exceeds joint means too. All five seeds favor BN+Mix on these local contrasts (exact signed-rank $p=.0625$; exploratory). The comparison changes both mixing and neighbor choice, not graph scoring alone. The direct-star constraint does not exclude routed broadcast. Appendix~\ref{app:closure} reports all nine methods, payloads and paired contrasts.

\paragraph{Label ownership.}
The strict protocol confines direct train/validation label access to the active party. Table~\ref{tab:joint-deployment} confirms that labels need not be explicitly distributed; logit gradients do not ensure label confidentiality.

\paragraph{Efficiency and robustness.}
In a separate active-party validation sensitivity suite (not Table~\ref{tab:hgb-main}), 10\% of labels yields 87.02/89.83\% versus 86.99/90.25\% with the full split. Refreshing every 50 rather than 20 epochs cuts refresh collection by 60\%.
A two-way stratified validation split gives 86.10/90.05\%, versus 86.99/90.25\%
with shared validation; paired intervals include zero. Three-way separation and held-out calibration remain untested.

Increasing the consensus depth confirms that the learned graph supports multi-hop prediction flow. Across $K\in\{1,2,3\}$, \method{} obtains 85.54/85.17/85.83\% on ACM Hard and 90.25/90.15/90.34\% on DBLP Hard, while the mean number of reachable parties increases from 1.67 at $K=1$ to 2.31 on ACM and 2.15 on DBLP at $K=3$. Because deeper propagation provides no consistent accuracy gain and communication grows linearly with $K$, we retain $K=1$ as the efficient default.

The advantage over Full Mesh grows as controlled weak predictors are added. In nested 3--18-party experiments with three useful predictors fixed, the \method{}--Full Mesh gap grows from zero to 12.59/5.16 percentage points on ACM/DBLP when 15 weak predictors are introduced. With three useful and two weak parties, gaps are 1.32/0.05 points and inference payload is 51.2/48.0\% lower. Over the sequence, \method{} retains approximately five links, whereas Full Mesh grows to 153 links.

Deployment sparsity persists as the party population increases, but exhaustive selection becomes computationally expensive. From 5 to 30 parties, candidate evaluations rise from 617 to 41,542 and selector time from 0.81 to 81.46 seconds per run (15 refreshes; derived means 0.054--5.431 s per refresh). Historical logs record CUDA but not the exact GPU/software build. The selected topology remains near five links. The current scalability bottleneck is therefore candidate scoring rather than sparse inference. Finally, selector sanity checks show that sparsity is not imposed by a fixed quota: with $m=0$, every ACM and DBLP Hard seed still selects a nonempty graph, averaging 2.6 and 3.0 links, and increasing $B$ does not force the selector to exhaust its edge budget. Full results appear in the appendix.

\section{Discussion}
Results reveal an interface-dependent role for topology. Global Top-$k$ and same-cardinality subset selection are efficient when only one active readout is required. Peer exchange has measurable local value at fixed state, and the rewiring audit shows conditional sensitivity to edge arrangement. However, broadcast and recipient-specific mixtures offer stronger local or joint alternatives in the matched-capacity study. These findings delimit, rather than establish the necessity of, whole-graph scoring. The alignment study shows that latent fusion is powerful with oracle useful-party identities. Selected edges encode objective-dependent deployment choices, not unique semantic relations among parties.

\section{Limitations and Conclusion}
The effectiveness of sparse collaboration depends on the deployment objective and communication constraints. Direct aggregation remains competitive for active-only deployment, while recipient-specific mixing offers further opportunities to improve local predictions. Joint optimization of topology and mixing weights is a promising extension. Our framework assumes aligned targets and shared output semantics without requiring representation alignment. Prediction exchange and active-party coordination provide no formal privacy guarantee, while cross-party calibration and independent validation for reliability estimation and topology selection remain open challenges. Our theoretical analysis establishes feasibility, probability preservation, and sparse communication bounds rather than approximation or generalization guarantees. The controlled HGB and MovieLens settings isolate collaboration effects but cannot fully capture naturally occurring federations, while the latent-fusion comparison is limited to ACM Hard. Five-seed evaluations and exploratory comparisons limit broader statistical conclusions. Although inference communication scales with the selected edges, candidate scoring, validation collection, and real-network deployment require further investigation. Overall, \method{} demonstrates that heterogeneous predictors can collaborate without aligning their internal representations. By learning sparse prediction topologies under distinct deployment objectives, our framework distinguishes the roles of participant selection and peer exchange, providing a flexible foundation for collaborative inference across heterogeneous vertical graph views.

\section*{Acknowledgments}
OpenAI ChatGPT and Codex were used to assist with experimental implementation, code debugging, result analysis, and reproducibility checks. The authors take full responsibility for the accuracy and integrity of the reported results.

\FloatBarrier
\bibliographystyle{aaai2027}
\bibliography{references}

\clearpage
\appendix
\setcounter{table}{0}
\setcounter{figure}{0}
\setcounter{equation}{0}
\setcounter{algorithm}{0}
\setcounter{proposition}{0}
\renewcommand{\thetable}{S\arabic{table}}
\renewcommand{\thefigure}{S\arabic{figure}}
\renewcommand{\theequation}{S\arabic{equation}}
\renewcommand{\thealgorithm}{S\arabic{algorithm}}
\renewcommand{\theproposition}{S\arabic{proposition}}
\renewcommand{\theHtable}{supp.\arabic{table}}
\renewcommand{\theHfigure}{supp.\arabic{figure}}
\renewcommand{\theHequation}{supp.\arabic{equation}}
\renewcommand{\theHalgorithm}{supp.\arabic{algorithm}}
\renewcommand{\theHproposition}{supp.\arabic{proposition}}
\input{appendix}
\FloatBarrier

\end{document}

%% file: appendix.tex
\section{Appendix Overview}

This appendix follows a three-level evidence hierarchy. \textbf{Primary evaluation} tests predictive and communication performance on the shuffled HGB cached-core benchmark and on MovieLens with explicitly heterogeneous local predictors. \textbf{Mechanism evaluation} separates participant selection, peer exchange, degree-dependent active readout, and deployment-specific objectives. \textbf{Boundary and robustness evaluation} studies weak-predictor scaling, active-party label location, multi-hop propagation, stronger-information latent-alignment references, control efficiency, scalability, and selector sanity checks.

\method{} is an inference-stage topology/readout mechanism layered over independently trained local predictors. At each scheduled refresh, a low-frequency active party uses held-out validation predictions to recompute the topology; the selector does not back-propagate into local models. The graph has two deployment roles: it determines which predictors participate in active readout, and its selected links carry peer prediction messages for party-local inference. An active-party readout additionally collects the post-consensus predictions that it consumes, whereas party-local readout requires no global collection.

The mechanism evidence supports an interface-dependent interpretation. Direct subset selection is a strong lower-cost alternative for active-only aggregation, while same-state interventions show that peer exchange materially improves connected parties' local predictions. Learned topology is therefore not claimed to be universally necessary for aggregation; its role in party-local or joint deployment is to change local inference; this does not imply superiority over direct broadcast or recipient-specific mixtures. A useful mental model is a consortium in which one coordinator needs an aggregate output while each member also operates a local downstream system. For example, a hospital registry may need one risk score while each hospital still needs an improved local alert; this is a motivating deployment pattern, not a claim that HGB or MovieLens instantiates that domain. The method does not provide a formal privacy guarantee and is not presented as a fully serverless end-to-end VFGL protocol. The MovieLens 15-party Main and Hard settings are controlled stress constructions rather than naturally occurring 15-organization federations.

\section{Evaluation Questions and Construction Details}

The experiments are organized around five questions: \textbf{Q1}, whether learned sparsity improves over dense, communication-matched, adaptive, and centralized prediction-selection references; \textbf{Q2}, whether the approach transfers to heterogeneous predictor interfaces constructed over real data; \textbf{Q3}, what graph structure provides beyond direct participant selection and edge-local adaptation; \textbf{Q4}, whether active, party-local, and joint deployments require different topology objectives; and \textbf{Q5}, how sparse prediction-space collaboration compares with stronger-information latent-alignment interfaces when genuine hidden states can be exported from identical frozen local predictors. The primary evidence for Q1 is the HGB comparison and nested weak-party scaling; Q2 is addressed by MovieLens; Q3--Q4 by the mechanism and deployment-objective audits; and Q5 by the ACM Hard five-seed alignment-reference study.

\paragraph{Controlled HGB construction.}
All parties classify the same aligned target nodes under the original HGB labels and the same dataset-level train/validation/test split; the controlled construction changes only each party's private feature/graph view. Useful predictors are instantiated from dataset-specific relation or KNN graph views. ACM uses PAP, PSP, and KNN views; DBLP uses APA, APCPA, APTPA, and KNN; IMDB uses MAM, MDM, and KNN.

Weak/noisy predictors are controlled distractors rather than relabeled tasks. For each weak/noisy party and seed, the private feature block is first permuted across target rows using a seed-specific row permutation and is then perturbed with zero-mean Gaussian noise of scale $1.0$. The party's private graph is replaced by an independently sampled random graph with configured degree $4$. Labels and train/validation/test membership are never changed by this construction. Main uses six useful and nine controlled weak/noisy predictors; Hard uses three useful and twelve controlled weak/noisy predictors. Party identities are reshuffled independently for every seed so that \method{} cannot exploit a fixed party index, and all compared methods receive the same cached local-prediction trajectories. This design isolates collaboration and topology effects rather than differences in target definition, data splitting, or local training runs.

\paragraph{Nested weak-party scaling.}
To isolate the effect of weak-predictor population size from the fixed Main/Hard endpoints, we keep three useful predictors fixed within each seed and incrementally add 0, 2, 5, 10, or 15 weak predictors. This produces nested 3-, 5-, 8-, 13-, and 18-party settings on ACM and DBLP. The design therefore measures how each collaboration mechanism changes as weak predictors are added to the same useful-predictor core rather than comparing only two independently constructed stress endpoints.

\paragraph{MovieLens task and party interfaces.}
We use the GroupLens MovieLens 1M release (\texttt{ml-1m.zip}). The prediction targets are the observed rating rows themselves: this is not implicit-feedback link prediction, and unobserved user--item pairs are never introduced as negatives. An observed row is positive when its rating is at least $4$ and negative when its rating is in $\{1,2,3\}$; no negative sampling is used.

For deterministic splitting, rating rows are ordered lexicographically by \texttt{(timestamp, user\_id, movie\_id)} and then divided chronologically into 70\% train, 10\% validation, and 20\% test partitions. The resulting ordered user--item rating rows form the common aligned target index used by all five parties. Each party receives a distinct private view and independently designed predictor family, but every party scores exactly the same aligned target rows. These are constructed heterogeneous interfaces over real data rather than a naturally occurring five-organization federation. The topology method sees only task-level prediction scores.

All trainable local predictors and fitted preprocessing statistics are estimated from the training partition only. This includes matrix-factorization state, local predictor parameters, popularity, mean-rating, positive-rate and count statistics, and the mean and standard deviation used for timestamp normalization. Validation labels are used only for reliability estimation and topology selection; test labels are reserved for final reporting. For binary recommendation, a positive-class probability $p_i[v]$ is represented as the compatible two-class vector $(1-p_i[v],p_i[v])$, so the same prediction-space consensus applies. The five interfaces are listed in Table~\ref{tab:supp-movielens-interfaces}.

\section{Algorithmic Details}

\subsection{Reliability, Consensus, and Readouts}

Let $\mathcal{M}(\cdot,\cdot)\in[0,1]$ denote the task-level validation metric: classification accuracy for HGB and MovieLens (test reporting uses ROC-AUC for MovieLens). For MovieLens, each scalar positive-class probability is represented as $(1-p,p)$, so all exchanged predictions lie in a common two-class simplex. Throughout, $\Delta^C=\{p\in\mathbb{R}_{\geq0}^{C}: \mathbf{1}^{\top}p=1\}$ denotes the shared $C$-class probability simplex. For topology-validation targets $\mathcal{V}_{\mathrm{topo}}$, party $i$ has reliability
\begin{equation}
r_i=\mathcal{M}\!\left(
P_i[\mathcal{V}_{\mathrm{topo}}],
y_{\mathcal{V}_{\mathrm{topo}}}
\right),
\qquad
\bar r_i=\max(r_i,10^{-3}).
\end{equation}
The implemented reliability exponent is $1.0$. For a candidate topology $E$, initialize $P_i^{(0)}(E)=P_i$. For a non-isolated party, define
\begin{equation}
\alpha_{ij}(E)=
\frac{\bar r_j}
{\sum_{\ell\in\Ni(E)}\bar r_\ell},
\qquad j\in\Ni(E),
\end{equation}
and update
\begin{equation}
P_i^{(k+1)}(E)=
\eta P_i^{(k)}(E)
+(1-\eta)\sum_{j\in\Ni(E)}
\alpha_{ij}(E)P_j^{(k)}(E).
\end{equation}
Isolated parties retain their current prediction. The reported configuration uses one consensus step and self-weight $\eta=0.85$.

\paragraph{Output-calibration boundary.}
Compatible class semantics make prediction vectors dimensionally exchangeable, but do not guarantee identical calibration across independently trained predictors. The reliability scores above are global validation metrics used for weighting; they are not a per-party calibration transform. Calibration-aware consensus is outside the present method definition.

The topology affects deployment through two distinct mechanisms. First, it determines the active-readout participant set and topology-dependent weights. Second, when $K>0$, it defines the peer links over which predictions are exchanged. For active-party readout, define
\begin{equation}
\mathcal{S}(E)=
\begin{cases}
\{i:\deg_E(i)>0\}, & E\neq\emptyset,\\
\{1,\ldots,N\}, & E=\emptyset.
\end{cases}
\end{equation}
Thus, non-isolated parties are read out when the topology contains at least one edge, and the edgeless topology falls back to all parties. The active party has no additional special term. For $i\in\mathcal{S}(E)$, the implemented readout weight is
\begin{equation}
\omega_i(E)=
\bar r_i\bigl(\deg_E(i)+1\bigr)^{1/2},
\end{equation}
and
\begin{equation}
Q_{\mathrm{active}}(E)=
\sum_{i\in\mathcal{S}(E)}
\frac{\omega_i(E)}
{\sum_{j\in\mathcal{S}(E)}\omega_j(E)}
P_i^{(K)}(E).
\end{equation}
The deployment objectives use the same task metric:
\begin{align}
s_{\mathrm{active}}(E)&=\mathcal{M}\!\left(
Q_{\mathrm{active}}(E)[\mathcal{V}_{\mathrm{topo}}],
 y_{\mathcal{V}_{\mathrm{topo}}}\right),\nonumber\\
s_{\mathrm{local}}(E)&=\frac{1}{N}\sum_{i=1}^{N}
\mathcal{M}\!\left(P_i^{(K)}(E)[\mathcal{V}_{\mathrm{topo}}],
 y_{\mathcal{V}_{\mathrm{topo}}}\right),\nonumber\\
s_{\mathrm{joint}}(E)&=\lambda s_{\mathrm{active}}(E)
+(1-\lambda)s_{\mathrm{local}}(E).
\end{align}

\paragraph{Validation-label flow.}
In the primary cached protocol, the held-out validation split supplies labels for reliability estimation, candidate-topology scoring, and validation-based epoch selection. Test labels are not used for any of these decisions and are reserved for final reporting.

\subsection{Greedy Topology Selection}

The constrained argmax in the main text defines a conceptual optimum $E^\star$. Algorithm~\ref{alg:supp-topology} is a greedy approximation and returns a feasible topology $\widehat E$; no global-optimality claim is made.

Unless otherwise stated, the candidate set is the complete undirected graph over the $N$ parties, $\Ec=\{\{i,j\}:1\le i<j\le N\}$. Let
\begin{equation}
\begin{aligned}
\mathcal{F}(E)=\bigl\{e\in\Ec\setminus E:\;&
|E\cup\{e\}|\le B,\;\\
&\deg_{E\cup\{e\}}(i)\le d_{\max}\ \forall i
\bigr\}.
\end{aligned}
\end{equation}
Each feasible extension is scored by running the complete consensus-and-readout pipeline on $E\cup\{e\}$.

\begin{algorithm}[t]
\caption{Validation-Assisted Sparse Topology Learning}
\label{alg:supp-topology}
\begin{algorithmic}[1]
\REQUIRE Validation predictions $\{P_i\}$, labels
$y_{\mathcal{V}_{\mathrm{topo}}}$, reliabilities $\{r_i\}$,
objective $s(\cdot)$, edge budget $B$, degree limit $d_{\max}$,
minimum links $m$, threshold $\tau$
\STATE $E\leftarrow\emptyset$; $q\leftarrow s(E)$
\WHILE{$|E|<B$}
\STATE Construct $\mathcal{F}(E)$
\IF{$\mathcal{F}(E)=\emptyset$}
\STATE \textbf{break}
\ENDIF
\FORALL{$e\in\mathcal{F}(E)$}
\STATE Run consensus and compute $q_e\leftarrow s(E\cup\{e\})$
\ENDFOR
\STATE $e^\star\leftarrow\arg\max_{e\in\mathcal{F}(E)} q_e$
\IF{$|E|<m$ or $q_{e^\star}-q\ge\tau$}
\STATE $E\leftarrow E\cup\{e^\star\}$; $q\leftarrow q_{e^\star}$
\ELSE
\STATE \textbf{break}
\ENDIF
\ENDWHILE
\RETURN $\widehat E\leftarrow E$
\end{algorithmic}
\end{algorithm}

For deterministic reproduction, candidates are ordered by descending pairwise utility and then by descending party indices. Here, the pairwise tie-break score is $u^{\mathrm{pair}}_{ij}$ defined in Eq.~\eqref{eq:supp-pair-utilities}; it affects only candidate ordering and graph-level score ties. If two candidate extensions have the same graph-level validation score, the candidate with higher pairwise utility is preferred; exact utility ties retain the first candidate in this deterministic order. The minimum-link parameter $m$ forces only the initial $m$ additions. For $m=0$, even the first edge must improve the validation objective by at least $\tau$, so an empty graph is permitted. Thereafter, the search stops when no feasible extension clears $\tau$; $B$ remains an upper bound rather than a required edge count.

\subsection{Optional Label-Location Training Variant}

For the stricter label-location setting, only active-party training code directly receives $y_{\mathcal{T}}$. Passive party $i$ sends train-node logits $Z_i[\mathcal{T}]$ to the active party. The active party evaluates
\begin{equation}
L_i=\operatorname{CE}(Z_i[\mathcal{T}],y_{\mathcal{T}})
\end{equation}
and returns
\begin{equation}
G_i=\frac{\partial L_i}{\partial Z_i[\mathcal{T}]}.
\end{equation}
Party $i$ back-propagates $G_i$ through its private model. The label values do not enter passive-party code directly. This separates the location of direct label access but does not establish label confidentiality: exact logit gradients can reveal label information. The protocol is therefore neither cryptographic nor differential-private.

\subsection{Communication Accounting}

Label-location training communicates $2(N-1)|\mathcal{T}|C$ scalars per epoch. One topology update collects at most $N|\mathcal{V}_{\mathrm{topo}}|C$ validation-prediction scalars. For $M$ inference targets and $K$ consensus steps, peer exchange costs
\begin{equation}
2|\widehat E|KMC.
\end{equation}
If every party has degree at most $d_{\max}$, then $2|\widehat E|\le Nd_{\max}$ and peer exchange is bounded by $Nd_{\max}KMC$, compared with $N(N-1)KMC$ for Full Mesh. Party-local readout needs no additional global collection. To match the benchmark accounting used in the main text, readout payload counts every prediction vector consumed by the readout: $|\mathcal{S}(\widehat E)|MC$ for the active readout, $NMC$ for Global Uniform or Reliability Vote, and $kMC$ for Global Top-$k$. Peer exchange counts modeled directional scalar transfers; readout payload is reported separately. Neither term is measured network traffic.

\section{Basic Properties and Proofs}\label{app:proofs}

\begin{proposition}[Feasibility and termination]
Algorithm~\ref{alg:supp-topology} returns a topology $\widehat E\subseteq\Ec$ satisfying $|\widehat E|\le B$ and $\deg_{\widehat E}(i)\le d_{\max}$ for every party $i$. It terminates after at most $B$ accepted edge additions.
\end{proposition}

\paragraph{Proof.}
The initial graph is $E_0=\emptyset$, which satisfies both $|E_0|\le B$ and $\deg_{E_0}(i)=0\le d_{\max}$ for all $i$. Suppose the current graph $E_t$ is feasible. Algorithm~\ref{alg:supp-topology} may add only an edge $e\in\mathcal{F}(E_t)$. By definition of $\mathcal{F}(E_t)$, $|E_t\cup\{e\}|\le B$ and $\deg_{E_t\cup\{e\}}(i)\le d_{\max}$ for every $i$. Hence feasibility is preserved by induction after every accepted update. Each accepted iteration adds exactly one previously absent edge, so after at most $B$ accepted updates the edge-budget condition prevents any further addition. The algorithm may stop earlier if $\mathcal{F}(E)=\emptyset$ or if the validation-gain condition fails. Therefore the returned graph is feasible and the procedure terminates after at most $B$ accepted edge additions. \hfill$\square$

\begin{proposition}[Simplex preservation]
Assume every local predictor maps each target to the same class simplex $\Delta^C$. Then every consensus update is well defined regardless of private encoder architecture or hidden dimension. Moreover, if $P_i^{(0)}[v]\in\Delta^C$ for every party $i$ and target $v$, then $P_i^{(k)}[v]\in\Delta^C$ for every $k\ge0$.
\end{proposition}

\paragraph{Proof.}
The consensus rule combines only vectors in $\R^C$; it never adds, multiplies, or compares private hidden representations. Thus heterogeneous latent spaces do not affect dimensional compatibility of the update. For a fixed non-isolated receiver $i$, the neighbor weights satisfy $\alpha_{ij}(E)\ge0$ because $\bar r_j\ge10^{-3}>0$, and
\[
\sum_{j\in\Ni(E)}\alpha_{ij}(E)=1.
\]
Because $0\le\eta\le1$, the complete update assigns nonnegative coefficients $\eta$ to the self prediction and $(1-\eta)\alpha_{ij}$ to each neighbor, whose sum is
\[
\eta+(1-\eta)\sum_{j\in\Ni(E)}\alpha_{ij}=1.
\]
Assume $P_i^{(k)}[v]\in\Delta^C$ and $P_j^{(k)}[v]\in\Delta^C$ for every $j\in\Ni(E)$. Then each coordinate of the update is nonnegative, and
\[
\mathbf{1}^{\top}P_i^{(k+1)}[v]
=\eta+(1-\eta)\sum_{j\in\Ni(E)}\alpha_{ij}=1.
\]
For isolated parties the prediction is unchanged. Hence $P_i^{(k+1)}[v]\in\Delta^C$. The claim follows for all $k$ by induction from the valid initial distributions. \hfill$\square$

\begin{proposition}[$K$-hop influence]
Condition on a fixed selected topology $E$ and fixed reliability weights. After $K$ consensus steps, the prediction $P_i^{(K)}(E)$ can depend only on initial predictions from parties whose graph distance from $i$ is at most $K$.
\end{proposition}

\paragraph{Proof.}
Conditioning on $E$ and the reliability weights fixes all mixing coefficients. Let $\mathcal{B}_K(i)$ denote the parties within $K$ hops of $i$ in $E$. For $K=0$, $P_i^{(0)}$ depends only on party $i$, so the claim holds because $\mathcal{B}_0(i)=\{i\}$. Assume that for some $K=k$, every $P_j^{(k)}$ depends only on initial predictions from $\mathcal{B}_k(j)$. The next update of party $i$ uses only $P_j^{(k)}$ for $j\in\{i\}\cup\Ni(E)$. Any party in $\mathcal{B}_k(j)$ for such a party $j$ is at distance at most $k+1$ from $i$. Therefore $P_i^{(k+1)}$ depends only on initial predictions from $\mathcal{B}_{k+1}(i)$. Induction proves the result.
\hfill$\square$

\begin{proposition}[Sparse communication bound]
For $M$ inference targets and $K$ consensus steps, bidirectional peer exchange over an undirected selected topology $\widehat E$ communicates $2|\widehat E|KMC$ scalars. If $\deg_{\widehat E}(i)\le d_{\max}$ for all $i$, then this cost is at most $Nd_{\max}KMC$. Full Mesh communicates $N(N-1)KMC$ scalars.
\end{proposition}

\paragraph{Proof.}
At one consensus step, each undirected edge carries one $M\times C$ prediction matrix in each direction, for $2MC$ modeled directional scalars. Repeating this over $|\widehat E|$ edges and $K$ steps gives $2|\widehat E|KMC$. By the handshake lemma,
\[
2|\widehat E|=\sum_{i=1}^{N}\deg_{\widehat E}(i)\le Nd_{\max},
\]
which yields the bound $Nd_{\max}KMC$. In Full Mesh, $|E|=N(N-1)/2$, so substituting into the exact peer-exchange expression gives $N(N-1)KMC$. \hfill$\square$

These results establish feasibility, finite termination, compatibility with heterogeneous private predictors, probability validity, propagation locality, and sparse communication scaling. They do not imply global topology optimality, formal privacy, or convergence of private non-convex local models.

\section{Primary Controlled Results: HGB Cached-Core}

The cached-core suite fixes local graph-view predictors, reshuffles useful/noisy party positions by seed, and gives every method the same cached local-prediction trajectories. Table~\ref{tab:supp-complete} reports the complete 13-method comparison used to support the main-text HGB claims. The full matrix is retained here so that dense, fixed sparse, matched sparse, adaptive, and centralized references can be inspected under one common protocol.

\paragraph{Comparison fairness.}
All methods within a seed use the same aligned targets, dataset split, party population, and cached local-predictor trajectories. Fixed and communication-matched sparse controls differ only in topology construction, while Adaptive Pairwise, Adaptive Complementarity, and \method{} reuse the same cached predictions and candidate-party population but apply their respective selection criteria. No method receives a different local predictor realization; method-specific topology rules differ by design.

\paragraph{Adaptive P2P baselines.}
Let $p_i(x)$ be party $i$'s validation probability vector and $\widehat y_i(x)=\arg\max_c p_{ic}(x)$. For validation set $\mathcal{D}_{\mathrm{val}}$, define the standalone accuracy $a_i$, pair-average accuracy $a_{ij}$, reliability $\rho_{ij}$, and pair gain $g_{ij}$ as
\begin{align}
a_i &= \frac{1}{|\mathcal{D}_{\mathrm{val}}|}
\sum_x \mathbf{1}[\widehat y_i(x)=y(x)], \nonumber\\
a_{ij} &= \frac{1}{|\mathcal{D}_{\mathrm{val}}|}
\sum_x \mathbf{1}\!\left[
\arg\max_c \tfrac12\bigl(p_{ic}(x)+p_{jc}(x)\bigr)=y(x)
\right], \nonumber\\
\rho_{ij} &= \tfrac12(a_i+a_j),
\qquad
g_{ij}=a_{ij}-\max(a_i,a_j).
\end{align}
We further use the corrective rate $c_{ij}$ (exactly one endpoint is correct), the jointly-wrong rate $w_{ij}$, and the mean Jensen--Shannon disagreement $d_{ij}$:
\begin{align}
c_{ij} &= \frac{1}{|\mathcal{D}_{\mathrm{val}}|}
\sum_x \mathbf{1}[\widehat y_i(x)=y(x)\ \mathrm{xor}\
\widehat y_j(x)=y(x)], \nonumber\\
w_{ij} &= \frac{1}{|\mathcal{D}_{\mathrm{val}}|}
\sum_x \mathbf{1}[\widehat y_i(x)\ne y(x),\widehat y_j(x)\ne y(x)],
\nonumber\\
d_{ij} &= \frac{1}{|\mathcal{D}_{\mathrm{val}}|}
\sum_x \operatorname{JSD}\!\left(p_i(x),p_j(x)\right).
\end{align}
The implemented cached-path utilities are
\begin{align}
u^{\mathrm{pair}}_{ij}
&=0.45a_{ij}+0.25\rho_{ij}+0.05d_{ij}, \nonumber\\
u^{\mathrm{comp}}_{ij}
&=0.45a_{ij}+0.20g_{ij}+0.25\rho_{ij}\nonumber\\
&\quad +0.30c_{ij}+0.05d_{ij}-0.20w_{ij}.
\label{eq:supp-pair-utilities}
\end{align}
Embedding-diversity terms are inactive because the cached HGB and MovieLens paths do not store embeddings. Each unordered pair is scored once, candidates are sorted by descending utility, and edges are admitted in that fixed order subject to the configured edge budget and degree limit. Exact utility ties are resolved by descending party indices, matching the implementation's reverse sort over $(u_{ij},i,j)$. The historical baseline rankings are fixed before insertion; the later matched-objective variants use the common graph-level gain stop on the first feasible ranked edge. After construction, both use the same consensus and topology-constrained active readout as the other P2P methods.

\paragraph{Matched sparse constructors.}
The matched controls use deterministic run-level constructors. Ring Matched rotates a party order by a seed-dependent offset and adds skip-distance edges until the requested sparse edge count is reached. Expander Matched uses a rotated circulant order with skip sequence $1,2,3,5,7$ and takes the required prefix. Random Matched first attempts a random regular construction under the degree constraint and, if needed to reach the requested count, fills remaining edges without enforcing that degree limit. These controls match sparse scale but do not use validation deployment scores.

\begin{table*}[!t]
\centering
\scriptsize
\setlength{\tabcolsep}{2.6pt}
\caption{Complete 13-method HGB Test@BestVal matrix (\%, mean $\pm$ standard deviation over five seeds) under the shuffled cached protocol. Within each comparison group, the best and second-best results are shown in \textbf{bold} and \underline{underlined}, respectively.}
\label{tab:supp-complete}
\begin{tabular}{lcccccc}
\toprule
Method & ACM Main & ACM Hard & DBLP Main & DBLP Hard & IMDB Main & IMDB Hard \\
\midrule

\multicolumn{7}{l}{\textit{Centralized prediction references}} \\
Global Uniform Vote
& $71.33\pm4.93$
& $56.11\pm6.08$
& $84.05\pm1.24$
& $63.56\pm2.71$
& $\underline{28.51\pm1.01}$
& $\underline{29.01\pm0.73}$ \\

Global Reliability Vote
& $\underline{86.06\pm2.29}$
& $\underline{75.98\pm4.32}$
& $\underline{90.96\pm0.52}$
& $\underline{88.08\pm1.44}$
& $\underline{28.51\pm0.76}$
& $28.93\pm1.57$ \\

Global Top-$k$
& $\mathbf{89.82\pm1.01}$
& $\mathbf{85.50\pm2.78}$
& $\mathbf{91.43\pm0.65}$
& $\mathbf{90.57\pm1.04}$
& $\mathbf{39.27\pm0.87}$
& $\mathbf{30.44\pm0.92}$ \\

\midrule
\multicolumn{7}{l}{\textit{Fixed P2P topologies}} \\
Ring
& $85.40\pm2.60$
& $\underline{74.93\pm4.46}$
& $\underline{90.61\pm0.51}$
& $86.68\pm1.34$
& $\mathbf{28.81\pm0.91}$
& $28.93\pm1.23$ \\

Random Regular
& $\underline{85.70\pm2.39}$
& $73.81\pm5.85$
& $\mathbf{90.86\pm0.46}$
& $\underline{87.27\pm1.76}$
& $28.37\pm0.90$
& $\underline{28.95\pm0.72}$ \\

Expander
& $85.40\pm2.60$
& $\underline{74.93\pm4.46}$
& $\underline{90.61\pm0.51}$
& $86.68\pm1.34$
& $\mathbf{28.81\pm0.91}$
& $28.93\pm1.23$ \\

Full Mesh
& $\mathbf{85.96\pm2.30}$
& $\mathbf{75.52\pm5.04}$
& $\mathbf{90.86\pm0.49}$
& $\mathbf{88.01\pm1.45}$
& $\underline{28.49\pm0.77}$
& $\mathbf{29.03\pm1.33}$ \\

\midrule
\multicolumn{7}{l}{\textit{Communication-matched sparse controls}} \\
Ring Matched
& $\mathbf{76.97\pm7.58}$
& $\underline{67.55\pm20.85}$
& $67.79\pm18.45$
& $51.01\pm23.18$
& $\underline{29.09\pm1.68}$
& $28.81\pm1.17$ \\

Random Matched
& $\underline{75.02\pm23.12}$
& $\mathbf{67.71\pm20.57}$
& $\mathbf{88.48\pm3.95}$
& $\mathbf{68.30\pm29.84}$
& $\mathbf{29.74\pm0.97}$
& $\mathbf{30.04\pm1.33}$ \\

Expander Matched
& $60.49\pm16.24$
& $40.82\pm16.64$
& $\underline{80.39\pm11.45}$
& $\underline{52.63\pm33.38}$
& $27.80\pm1.28$
& $\underline{28.95\pm0.88}$ \\

\midrule
\multicolumn{7}{l}{\textit{Adaptive sparse P2P methods}} \\
Adaptive Pairwise
& $\underline{86.56\pm2.46}$
& $76.41\pm4.57$
& $\underline{90.96\pm0.52}$
& $\underline{87.91\pm1.34}$
& $\underline{28.71\pm0.59}$
& $\underline{29.19\pm1.30}$ \\

Adaptive Complementarity
& $85.86\pm1.77$
& $\underline{76.74\pm5.19}$
& $90.69\pm0.53$
& $87.32\pm1.60$
& $28.51\pm0.89$
& $28.87\pm1.18$ \\

\method{}
& $\mathbf{89.52\pm1.71}$
& $\mathbf{85.54\pm2.91}$
& $\mathbf{91.50\pm1.37}$
& $\mathbf{90.25\pm1.14}$
& $\mathbf{38.65\pm0.86}$
& $\mathbf{30.08\pm0.97}$ \\

\bottomrule
\end{tabular}
\end{table*}

The communication-matched controls are reported individually in Table~\ref{tab:supp-complete}. Any post-hoc envelope formed by selecting the best matched family using test performance is treated only as a diagnostic and is not a deployable baseline.

\paragraph{Why IMDB behaves differently.}
The complete matrix shows a qualitatively different IMDB regime. Non-selective methods remain near 28--29\%, while methods with explicit participant selection (Global Top-$k$ and \method{}) rise sharply on IMDB Main. We therefore treat IMDB primarily as evidence that filtering harmful predictors matters, not as evidence that graph structure itself explains the gain. The present artifact does not contain a matched per-party quality-distribution diagnostic sufficient to explain why this separation is larger on IMDB; that remains a targeted analysis gap.

\section{Mechanism: When Is a Graph Actually Needed?}
\label{sec:supp-mechanism}

The central mechanism question is not merely whether a sparse graph performs well, but which parts of the graph-based pipeline matter for which deployment interface. We therefore separate \emph{peer exchange}, \emph{direct participant selection}, and \emph{degree-dependent active readout}.

\subsection{Topology Provenance}

The paper-evaluation replay uses the cached \texttt{probs\_val\_epochs}/\texttt{probs\_test\_epochs} trajectories and reproduces all ten ACM/DBLP Hard Test@BestVal runs within float32/CPU tolerance. A historical metadata field stored final/last-refresh edge identities, whereas Test@BestVal may correspond to an earlier topology. Headline Test@BestVal and the five-edge count are unaffected. All mechanism analyses below therefore use the replayed topology present at the selected best-validation state rather than historical \texttt{selected\_edges} metadata.

\subsection{Peer Exchange}

Varying $K$ while rerunning topology selection is not a pure no-message ablation, because $K$ changes both the communication operator and the topology optimized on validation data. Indeed, independently reselected $K=0$ obtains similar active accuracy to the default but selects a different graph in every audited seed; mean edge-set Jaccard similarity is 0.410 on ACM and 0.164 on DBLP. Together with the degree-weighting audit below (same topology in only 1/10 reselections), this rules out interpreting the selected edge identities as a unique semantic structure. The supported interpretation is narrower: distinct sparse graphs can be near-equivalent in deployment utility. We call this structural multiplicity and evaluate utility separately from edge identity.

To isolate exchange, condition A is the exact paper default ($K=1$). Condition C takes A's best-validation epoch, topology, participant set, degree vector, reliability vector, and prediction snapshot and changes only $K=1\rightarrow0$. Condition D replays A's exact topology trajectory with exchange disabled and selects its own Test@BestVal epoch. Condition B reruns the full pipeline with $K=0$ and independently reselects topology.

\begin{table*}[!t]
\centering
\scriptsize
\setlength{\tabcolsep}{3.6pt}
\caption{Peer-exchange decomposition on Hard settings. Deltas are default $K=1$ minus the comparator.}
\label{tab:supp-exchange-decomposition}
\begin{tabular}{llrrrr}
\toprule
Dataset & Comparison & Active $\Delta$ & Active $p$ & Local $\Delta$ & Local $p$ \\
\midrule
ACM & Same state, $K=0$ (A--C) & $-0.20$ & $0.3046$ & $+1.85$ & $0.002244$ \\
DBLP & Same state, $K=0$ (A--C) & $+0.05$ & $0.1778$ & $+2.67$ & $6.677{\times}10^{-5}$ \\
ACM & Fixed default trajectory (A--D) & $-0.26$ & $0.5965$ & $+1.85$ & $0.003688$ \\
DBLP & Fixed default trajectory (A--D) & $+0.02$ & $0.8276$ & $+2.69$ & $3.293{\times}10^{-5}$ \\
ACM & Reselected $K=0$ (A--B) & $-0.23$ & $0.4814$ & $+1.78$ & $0.004595$ \\
DBLP & Reselected $K=0$ (A--B) & $-0.22$ & $0.4634$ & $+2.94$ & $1.702{\times}10^{-5}$ \\
\bottomrule
\end{tabular}
\end{table*}

The same-state intervention is the primary mechanism diagnostic. It changes active accuracy by only $-0.20$ points on ACM and $+0.05$ on DBLP, but peer exchange raises all-party local mean by 1.85 and 2.67 points. Isolated parties are unchanged by construction. Among non-isolated parties, the mean benefits are 4.79 points on ACM and 7.16 points on DBLP. Thus, active and party-local interfaces rely on different mechanisms: exchange contributes little to the single aggregate active readout in these audited settings, but materially improves local predictions for connected parties.

\subsection{Direct Participant Selection}

The active-readout audit asks whether a graph is needed when deployment requires only one aggregate prediction. At each default topology refresh, both subset baselines receive the same participant cardinality $q=|\mathcal{S}(E)|$. Top-Reliability-$q$ selects the $q$ highest-validation reliabilities and aggregates them with normalized reliability weights. Greedy-Subset-$q$ starts from the empty set and repeatedly adds the party whose candidate subset gives the best validation readout, using reliability and then a deterministic party-index order for ties. Neither method defines graph edges or performs peer exchange. Test labels are evaluated only after selection.

\begin{table*}[!t]
\centering
\scriptsize
\setlength{\tabcolsep}{3.2pt}
\caption{Same-cardinality active-only deployment. Accuracy is Test@BestVal; communication is mean logical inference scalars (peer exchange plus readout). Paired $p$-values compare accuracy with \method{}.}
\label{tab:supp-subset-baselines}
\begin{tabular}{lrrrrrr}
\toprule
& \multicolumn{3}{c}{ACM Hard} & \multicolumn{3}{c}{DBLP Hard} \\
Method & Acc. & Comm. & $p$ & Acc. & Comm. & $p$ \\
\midrule
\method{} & 85.54 & 143,385 & -- & 90.25 & 253,157 & -- \\
Top-Reliability-$q$ & 86.03 & 49,005 & $0.5312$ & 90.57 & 94,122 & $0.1727$ \\
Greedy-Subset-$q$ & 86.59 & 50,820 & $0.3454$ & 90.42 & 97,368 & $0.5049$ \\
\bottomrule
\end{tabular}
\end{table*}

The subset baselines match or slightly exceed \method{} in mean active accuracy, but none of the five-seed paired accuracy differences is significant. Communication is substantially lower because the subset methods perform only readout collection: relative to Top-Reliability-$q$, \method{} uses 94,380 more scalars on ACM ($p=1.84\times10^{-6}$) and 159,034 more on DBLP ($p=1.038\times10^{-6}$); relative to Greedy-Subset-$q$, the corresponding gaps are 92,565 ($p=1.077\times10^{-5}$) and 155,789 ($p=2.532\times10^{-6}$).

The result does not support a claim that graph structure is necessary for active-only aggregation. Direct subset selection provides similar or higher mean accuracy at substantially lower communication in these audited settings. Party-local or joint deployment provides a motivation for peer links; the additional matched-capacity comparison tests simpler alternatives explicitly.

\subsection{Degree-Dependent Active Readout}

The active readout uses
\[
\omega_i(E)=\bar r_i(\deg_E(i)+1)^{1/2}.
\]
We verify that the default exponent $0.5$ exactly reproduces the implemented readout and then remove the degree factor either at the same state or under full reselection.

\begin{table}[!t]
\centering
\scriptsize
\setlength{\tabcolsep}{3.4pt}
\caption{Degree-weighting audit on Hard settings. Active-score deltas are default minus the no-degree comparator.}
\label{tab:supp-degree-decomposition}
\begin{tabular}{lrrl}
\toprule
Comparison & ACM $\Delta$ & DBLP $\Delta$ & Structure note \\
\midrule
Fixed state, no degree & $+0.40$ & $+0.12$ & State fixed \\
Reselection, no degree & $-0.16$ & $+0.05$ & Same topology: 1/10 \\
Participant agreement & -- & -- & Same set: 3/10 \\
\bottomrule
\end{tabular}
\end{table}

At the same state, the direct degree effect is small ($p=.08016$ on ACM and $p=.298$ on DBLP). Under full reselection, the active difference is likewise small ($p=.4859$ and $p=.8746$). The factor nevertheless changes which near-equivalent structure is selected: default and no-degree reselection choose the same topology in only 1/10 runs and the same participant set in 3/10. Degree weighting therefore changes structural preference more than headline active utility.

\subsection{Mechanism Conclusion}

Taken together, the audits support a multi-interface interpretation: \textbf{active-only deployment} is largely a participant-selection problem; \textbf{party-local deployment} benefits from peer exchange; and \textbf{joint deployment} must trade active readout against local improvement. The next section therefore evaluates objectives aligned explicitly with these deployment requirements.

\section{Deployment-Aware Objectives}

The mechanism audit shows that active aggregation and party-local improvement depend on different components. We therefore compare topology objectives aligned with the intended deployment interface. These experiments use the strict active-party label-location protocol: only the active-party training code receives labels directly, while passive parties send train-node logits and receive logit-space gradients. This is an API-separation protocol, not a label-confidentiality guarantee.

Tables~\ref{tab:supp-objective-acm} and~\ref{tab:supp-objective-dblp} compare active, party-local, and joint topology objectives using the same all-party local-mean definition. Joint objectives use
\[
s_{\mathrm{joint}}(E)=\lambda s_{\mathrm{active}}(E)
+(1-\lambda)s_{\mathrm{local}}(E),
\]
with $\lambda\in\{0.25,0.50,0.75\}$.

\begin{table*}[!t]
\centering
\scriptsize
\setlength{\tabcolsep}{3pt}
\caption{ACM Hard readout-objective topology results under the strict active-party label-location protocol. Communication entries are peer/readout/control scalars; bold and underlined values denote the best and second-best results within each metric.}
\label{tab:supp-objective-acm}
\begin{tabular}{llccrl}
\toprule
Method & Objective & Active & Local mean & Edges & Peer / Readout / Control \\
\midrule
Active Local Only & active & $34.99\pm1.33$ & $37.83\pm3.75$ & 0.0 & 0 / 0 / 0 \\
Global Top-$k$ & active & $85.77\pm2.27$ & $41.19\pm1.16$ & 0.0 & 0 / 45,375 / 0 \\
Full Mesh & active & $76.14\pm4.98$ & $43.07\pm0.89$ & 105.0 & 1,905,750 / 136,125 / 0 \\
\method{}-active & active & $\underline{86.89\pm2.26}$ & $43.68\pm0.45$ & 5.0 & 90,750 / 50,820 / 203,850 \\
\method{}-local & local & $84.74\pm2.14$ & $\underline{43.85\pm0.35}$ & 6.6 & 119,790 / 81,675 / 203,850 \\
\method{}-joint-$0.25$ & joint & $86.43\pm1.95$ & $\mathbf{43.94\pm0.33}$ & 5.0 & 90,750 / 47,190 / 203,850 \\
\method{}-joint-$0.50$ & joint & $\mathbf{86.99\pm2.19}$ & $43.79\pm0.45$ & 5.0 & 90,750 / 47,190 / 203,850 \\
\method{}-joint-$0.75$ & joint & $86.85\pm2.38$ & $43.80\pm0.46$ & 5.2 & 94,380 / 49,005 / 203,850 \\
\bottomrule
\end{tabular}
\end{table*}

\begin{table*}[!t]
\centering
\scriptsize
\setlength{\tabcolsep}{3pt}
\caption{DBLP Hard readout-objective topology results under the strict active-party label-location protocol. Bold and underlined values denote the best and second-best results within each metric.}
\label{tab:supp-objective-dblp}
\begin{tabular}{llccrl}
\toprule
Method & Objective & Active & Local mean & Edges & Peer / Readout / Control \\
\midrule
Active Local Only & active & $27.05\pm1.33$ & $31.35\pm2.34$ & 0.0 & 0 / 0 / 0 \\
Global Top-$k$ & active & $\mathbf{90.20\pm1.26}$ & $33.33\pm0.54$ & 0.0 & 0 / 81,140 / 0 \\
Full Mesh & active & $87.44\pm1.74$ & $37.73\pm0.45$ & 105.0 & 3,407,880 / 243,420 / 0 \\
\method{}-active & active & $89.80\pm1.07$ & $35.95\pm1.45$ & 5.2 & 168,771 / 110,350 / 363,600 \\
\method{}-local & local & $89.43\pm1.67$ & $\mathbf{38.76\pm0.39}$ & 7.6 & 246,666 / 165,526 / 363,600 \\
\method{}-joint-$0.25$ & joint & $\underline{90.15\pm1.38}$ & $\underline{38.45\pm0.42}$ & 6.0 & 194,736 / 133,070 / 363,600 \\
\method{}-joint-$0.50$ & joint & $89.95\pm1.40$ & $38.25\pm0.76$ & 5.4 & 175,262 / 120,087 / 363,600 \\
\method{}-joint-$0.75$ & joint & $89.88\pm1.11$ & $37.63\pm0.68$ & 5.4 & 175,262 / 103,859 / 363,600 \\
\bottomrule
\end{tabular}
\end{table*}

The results confirm that no single objective dominates every deployment interface. On ACM Hard, joint-$0.50$ gives the best active readout, while joint-$0.25$ gives the best local mean. On DBLP Hard, Global Top-$k$ remains the strongest active-only reference, while the local objective gives the best local mean and joint-$0.25$ provides the strongest combined trade-off among \method{} variants. These results are consistent with the mechanism audit: active-only aggregation can be handled by direct selection, whereas party-local and joint deployments motivate peer exchange without establishing that a learned whole graph is necessary.

\section{Robustness to Weak Predictors}

The nested experiment fixes the same three useful predictors within each seed and adds 0, 2, 5, 10, or 15 weak predictors. This isolates the effect of weak-predictor population size from the independently constructed Main/Hard endpoints.

\begin{table*}[!t]
\centering
\scriptsize
\setlength{\tabcolsep}{4.0pt}
\caption{Nested weak-party scaling with three useful predictors fixed. Values are five-seed mean Test@BestVal accuracies (\%); links are mean selected undirected links.}
\label{tab:supp-weak-scaling}
\begin{tabular}{lrrrrr}
\toprule
Dataset & Weak parties & \method{} & Full Mesh & \method{} links & Full Mesh links \\
\midrule
ACM & 0  & 86.66 & 86.66 & 3.0 & 3 \\
ACM & 2  & 85.27 & 83.95 & 4.0 & 10 \\
ACM & 5  & 84.09 & 80.36 & 5.0 & 28 \\
ACM & 10 & 84.22 & 75.12 & 5.0 & 78 \\
ACM & 15 & 84.25 & 71.66 & 5.0 & 153 \\
\midrule
DBLP & 0  & 89.31 & 89.31 & 3.0 & 3 \\
DBLP & 2  & 89.02 & 88.97 & 4.2 & 10 \\
DBLP & 5  & 88.70 & 87.86 & 5.2 & 28 \\
DBLP & 10 & 88.67 & 86.27 & 5.2 & 78 \\
DBLP & 15 & 88.55 & 83.39 & 5.2 & 153 \\
\bottomrule
\end{tabular}
\end{table*}

With no weak predictors, \method{} and Full Mesh coincide. As the weak-party count increases to 15, the \method{}--Full Mesh gap widens to 12.59 points on ACM and 5.16 points on DBLP. Over the same sequence, \method{} retains about five links while Full Mesh grows to 153 links at 18 parties. On ACM, \method{} decreases by only 2.41 points from 0 to 15 weak predictors, compared with a 15.00-point drop for Full Mesh. On DBLP, the corresponding drops are 0.76 and 5.92 points. Adaptive Pairwise and Adaptive Complementarity also degrade more strongly than whole-graph selection as weak predictors are added.

This controlled sequence supports a narrow mechanism claim: dense and edge-local collaboration become increasingly vulnerable as the candidate party population contains more weak predictors, whereas graph-level deployment scoring remains comparatively stable. It does not establish a universal law for naturally occurring organizations or architectural heterogeneity.

\section{Heterogeneous Real-Data Predictors: MovieLens}
\label{sec:supp-movielens}

\begin{figure}[!t]
\centering
\includegraphics[width=\columnwidth]{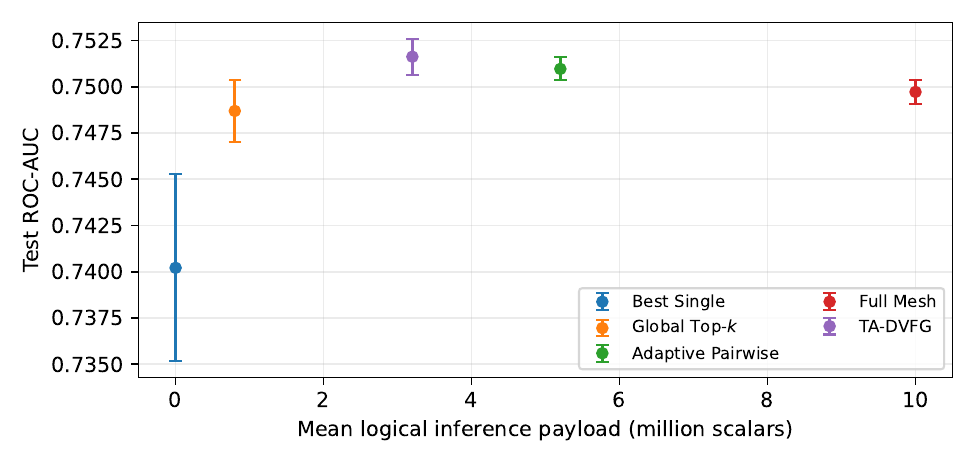}
\caption{MovieLens-5: mean test ROC-AUC versus mean logical inference payload. Vertical bars denote one sample standard deviation across seeds 42--46; they are not confidence intervals.}
\label{fig:movielens-evidence}
\end{figure}

MovieLens complements the controlled HGB suite with heterogeneous predictor interfaces constructed over aligned real-data recommendation targets. All MovieLens values reported below come from the leakage-safe rerun with train-only timestamp normalization. We use GroupLens MovieLens 1M (\texttt{ml-1m.zip}) and the exact observed-rating task construction defined above: rating $\ge4$ is positive, ratings $1$--$3$ are negative, unobserved pairs are excluded, and no negative sampling is used. Rows are ordered by \texttt{(timestamp, user\_id, movie\_id)} and split chronologically 70/10/20. The five-party experiment uses distinct private views and predictor families, while the 15-party Main and Hard variants are controlled weak-predictor stress settings. All parties score the same ordered aligned rating rows, validation accuracy is the selection metric and ROC-AUC is the test metric, and all reported results use seeds 42--46. All model fitting, feature statistics, and timestamp normalization are train-only; validation is reserved for reliability/topology selection and test labels for final reporting.

\begin{table}[!t]
\centering
\footnotesize
\setlength{\tabcolsep}{3.5pt}
\caption{Five-party MovieLens predictor interfaces.}
\label{tab:supp-movielens-interfaces}
\begin{tabular}{cll}
\toprule
Party & Private view & Predictor family \\
\midrule
$P_1$ & Rating interactions & Matrix factorization \\
$P_2$ & User profiles & MLP \\
$P_3$ & Popularity / temporal & MLP \\
$P_4$ & Movie metadata & MLP \\
$P_5$ & Genre similarity & KNN-augmented MLP \\
\bottomrule
\end{tabular}
\end{table}

\begin{table*}[!t]
\centering
\caption{MovieLens summary over seeds 42--46. Left: five-party comparison, including no-collaboration and centralized references. Right: controlled 15-party weak-predictor stress settings.}
\label{tab:supp-movielens-summary}
\begin{minipage}[t]{0.43\textwidth}
\centering
\footnotesize
\textbf{Five-party comparison}\\[2pt]
\resizebox{\linewidth}{!}{%
\begin{tabular}{lrr}
\toprule
Method & ROC-AUC & Total communication \\
\midrule
Best Single & $0.7402\pm0.0051$ & 0.00M \\
Global Top-$k$ & $0.7487\pm0.0017$ & 0.80M \\
Adaptive Pairwise & $0.7510\pm0.0006$ & 5.20M \\
Full Mesh & $0.7497\pm0.0007$ & 10.00M \\
\method{} & $\mathbf{0.7516\pm0.0010}$ & 3.20M \\
\bottomrule
\end{tabular}%
}
\end{minipage}
\hfill
\begin{minipage}[t]{0.54\textwidth}
\centering
\footnotesize
\textbf{Fifteen-party Main/Hard stress settings}\\[2pt]
\resizebox{\linewidth}{!}{%
\begin{tabular}{lrrrr}
\toprule
Method & Main AUC & Main links & Hard AUC & Hard links \\
\midrule
Adaptive Pairwise & 0.7460 & 14.6 & 0.7440 & 14.2 \\
Full Mesh & 0.7457 & 105.0 & 0.7435 & 105.0 \\
\method{} & \textbf{0.7516} & \textbf{5.2} & \textbf{0.7498} & \textbf{5.0} \\
\bottomrule
\end{tabular}%
}
\end{minipage}
\end{table*}

\paragraph{Resolved MovieLens configuration.}
MovieLens-5 uses $B=6$, $m=k=2$; MovieLens-15 uses $B=15$, $m=k=5$. Both use $d_{\max}=2$, $\tau=0$, $K=1$, $\eta=.85$, validation accuracy, test ROC-AUC, one cached final local state and one adaptive refresh. Three submitted 15-party baseline cells are corrected to the archived leakage-safe July 5 run means: Main Full Mesh .7457, Hard Adaptive Pairwise .7440, Hard Full Mesh .7435. The earlier inconsistent table-generating version was not recovered.

\paragraph{Five-party comparison.}
Table~\ref{tab:supp-movielens-summary} includes Best Single at zero communication. All collaborative methods achieve higher mean AUC than Best Single in this five-party experiment. This result is consistent with a predictive benefit from prediction-level collaboration, although the paper emphasizes the communication--accuracy trade-off rather than a large AUC margin. The five predictors differ in private view, model family, parameter count, validation ROC-AUC, test ROC-AUC, and validation--test generalization gap. Exact parameter counts are included in the submitted code/data package.

\paragraph{Fifteen-party stress settings.}
These controlled settings support the narrower claim that sparse graph-level selection is useful when many weak predictors are available. By themselves, they do not establish a monotonic law over noisy-party count; that question is tested separately by the nested HGB scaling study. The direct latent-alignment study is likewise limited to ACM Hard and frozen local predictors and should not be read as evidence that prediction-space collaboration universally dominates every possible latent interface.

\section{Representation-Alignment Boundary Study}
\label{sec:supp-alignment}

This study asks whether a shared latent projection removes the need for prediction-space topology learning. It is deliberately separated from the historical headline caches: a comparability audit found different predictor realizations, so every method below is recomputed within the same fresh frozen-predictor suite for each seed. Historical headline values are not mixed into this comparison.

\paragraph{Hidden-state export and fairness.}
The export path calls the existing frozen local encoder and then the unchanged classifier head; no hidden states are synthesized from logits or probabilities. Across seeds 42--46, all 75 party--seed equivalence checks pass exactly: exporting hidden states changes neither logits, probabilities, validation predictions, nor test predictions. Local encoders and original classifier heads remain frozen. Validation labels are used only for reliability ranking, fusion hyperparameter selection, early stopping, and checkpoint selection; test labels are audit-only.

The latent methods are centralized stronger-information references rather than communication-matched P2P baselines. They collect genuine hidden states and learn new projection/fusion modules. The useful-only method additionally uses oracle knowledge of the controlled benchmark's useful-party identities and is diagnostic only.

\begin{table}[!t]
\centering
\scriptsize
\setlength{\tabcolsep}{3.0pt}
\caption{ACM Hard five-seed direct alignment-reference study (Test@BestVal and Macro-F1, mean $\pm$ standard deviation over five seeds), using the same aggregation convention as the main text. All methods within a seed use the same fresh frozen local predictors.}
\label{tab:supp-alignment-acmhard5}
\begin{tabular}{lcc}
\toprule
Method & Test@BestVal & Macro-F1 \\
\midrule
Useful-Only latent fusion (oracle) & $88.93\pm0.94$ & $89.04\pm0.92$ \\
Global Top-$k$ & $86.19\pm0.95$ & $86.19\pm0.97$ \\
\method{} & $85.60\pm1.16$ & $85.64\pm1.18$ \\
Best Single & $82.80\pm1.65$ & $82.90\pm1.60$ \\
Full Mesh prediction consensus & $77.83\pm2.00$ & $77.81\pm2.01$ \\
Reliability-Selected P\&M & $77.10\pm0.93$ & $77.25\pm0.92$ \\
Project-and-Mean & $59.41\pm1.51$ & $59.63\pm1.52$ \\
\bottomrule
\end{tabular}
\end{table}

The table retains the focused comparison needed for the alignment question. Additional failed gated/concatenation variants are preserved in the submitted code/data package rather than treated as primary evidence.

The primary paired comparison is Reliability-Selected Project-and-Mean minus \method{}: $-8.50$ points, with 95\% CI $[-10.47,-6.54]$, paired $t$-test $p=2.76\times10^{-4}$, and win/tie/loss $0/0/5$ relative to \method{}. Reliability selection therefore recovers a substantial fraction of the loss suffered by naive all-party fusion but remains below \method{} in this five-seed ACM Hard suite.

\begin{figure*}[!t]
\centering
\includegraphics[draft=false,height=0.18\textheight,keepaspectratio]{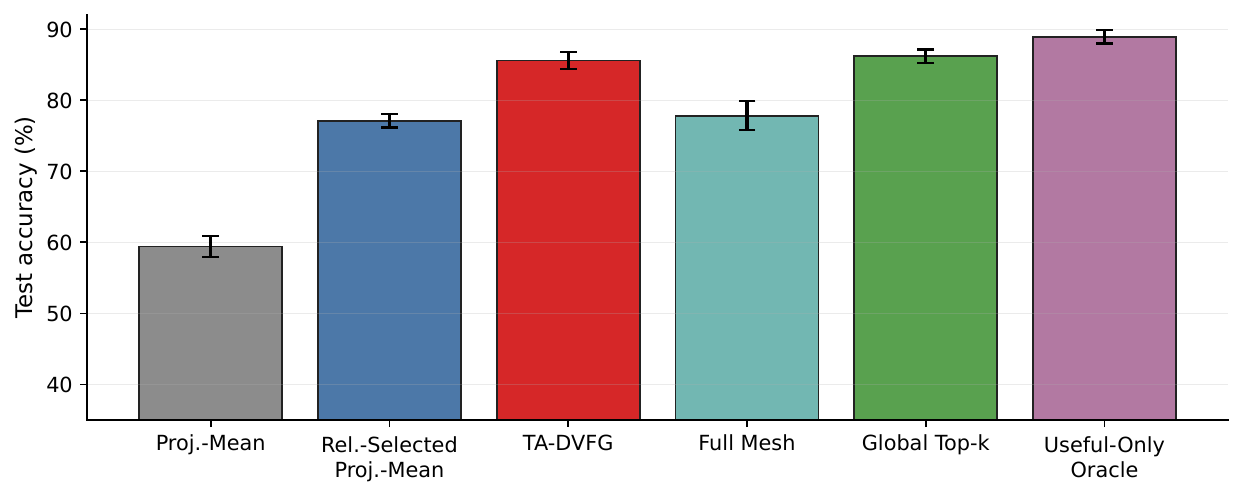}\hfill
\includegraphics[draft=false,height=0.18\textheight,keepaspectratio]{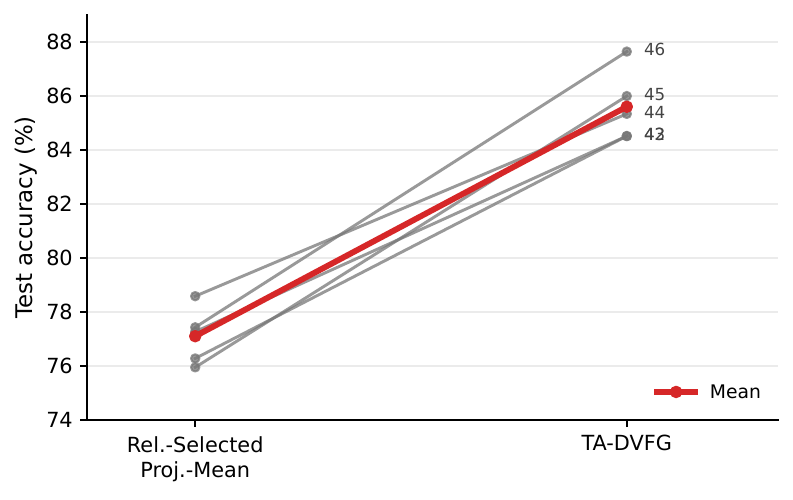}
\caption{ACM Hard alignment-reference diagnostics. Left: five-seed mean performance with one-standard-deviation error bars; the useful-only latent row is an oracle diagnostic. Right: paired per-seed comparison between Reliability-Selected Project-and-Mean and \method{} on identical frozen local predictors.}
\label{fig:supp-alignment-diagnostics}
\end{figure*}

\paragraph{Party-selection diagnostic.}
Reliability-selected latent fusion selects all three useful parties and two weak parties in every seed. The useful-only oracle removes those two weak selected parties and reaches $88.93\pm0.94\%$, showing that latent fusion is not intrinsically weak when useful-party identities are known. The deployable difficulty is selecting and combining parties without that oracle information.

\paragraph{Capability and payload boundaries.}
Table~\ref{tab:supp-alignment-boundaries} separates hidden-state collection, prediction collection, and peer exchange. The latent references require centralized hidden-state collection and a shared projection interface. \method{} never collects hidden states: consensus exchange is sparse P2P, an active readout may collect post-consensus predictions, and party-local readout requires no global collection.

\begin{table*}[!t]
\centering
\caption{Interface and payload-accounting boundaries for the ACM Hard alignment references. Hidden payload is vector width per target. Prediction payload/run reports centralized prediction collection for Global Top-$k$ and sparse peer exchange for \method{}; active-readout collection is accounted separately in the deployment tables. These payload columns represent different communication interfaces and are not intended as a direct byte-for-byte comparison.}
\label{tab:supp-alignment-boundaries}
\scriptsize
\textbf{Capability boundary}\\[2pt]
\begin{tabular}{lccccc}
\toprule
Method & Hidden-state collection & Prediction collection & Shared proj. & Sparse P2P & Party-local readout \\
\midrule
Global Top-$k$ & No & Yes & No & No & No \\
\method{} & No & Active readout only & No & Yes & Yes \\
Reliability-Selected P\&M & Yes & No & Yes & No & No \\
Useful-Only latent fusion (oracle) & Yes & No & Yes & No & No \\
\bottomrule
\end{tabular}

\vspace{5pt}
\textbf{Payload and trainable fusion parameters}\\[2pt]
\begin{tabular}{lrrrr}
\toprule
Method & Hidden width/target & Prediction payload/run & Fusion params & Hidden train cache \\
\midrule
Global Top-$k$ & 0 & 45,375 & 0 & 0 \\
\method{} & 0 & 90,750 & 0 & 0 \\
Reliability-Selected P\&M & 160 & 0 & 10,819 & 968,000 \\
Project-and-Mean & 480 & 0 & 32,259 & 2,904,000 \\
Useful-Only latent fusion (oracle) & 96 & 0 & 6,531 & 580,800 \\
\bottomrule
\end{tabular}
\end{table*}

\section{Protocol Robustness: Active-Party Validation and Label Location}
\label{sec:supp-protocol}

The first audit restricts validation reliability estimation and topology scoring to the active party with direct label access while reusing the supervised cached predictors from the shuffled HGB core. The second audit also restricts direct training-label access: passive parties send train-node logits and receive logit-space gradients. Because exact gradients can reveal label information, this is a label-location/API-separation audit rather than a label-confidentiality guarantee. Individual matched sparse controls remain in Table~\ref{tab:supp-complete}; no post-hoc best-matched aggregate is used here.

\begin{table*}[!t]
\centering
\caption{Active-party validation and label-location training audits. All values are Test@BestVal accuracy (\%, mean $\pm$ standard deviation). Individual matched sparse controls are reported separately in Table~\ref{tab:supp-complete}; no post-hoc best-matched aggregate is used here.}
\label{tab:supp-active-label-audits}
\scriptsize
\textbf{Active-party validation over seeds 42--46}\\[2pt]
\begin{tabular}{lccccr}
\toprule
Setting & \method{} & Global Top-$k$ & Full Mesh & $\Delta$ Full & Links \\
\midrule
ACM Main & $89.92\pm1.54$ & $89.82\pm1.01$ & $85.96\pm2.30$ & $+3.95$ & $5.2$ \\
ACM Hard & $86.99\pm2.73$ & $85.50\pm2.78$ & $75.52\pm5.04$ & $+11.47$ & $5.2$ \\
DBLP Main & $91.72\pm1.05$ & $91.43\pm0.65$ & $90.86\pm0.49$ & $+0.86$ & $5.6$ \\
DBLP Hard & $90.25\pm1.12$ & $90.57\pm1.04$ & $88.01\pm1.45$ & $+2.24$ & $5.2$ \\
\bottomrule
\end{tabular}

\vspace{5pt}
\textbf{Hard-setting label-location training}\\[2pt]
\begin{tabular}{lccc}
\toprule
Dataset & \method{} & Global Top-$k$ & Full Mesh \\
\midrule
ACM & $86.79\pm2.20$ & $85.83\pm2.33$ & $76.21\pm4.24$ \\
DBLP & $89.78\pm0.98$ & $90.49\pm1.02$ & $87.69\pm1.31$ \\
\bottomrule
\end{tabular}
\end{table*}

Restricting direct validation access to the active party preserves the main qualitative comparison across ACM and DBLP. Under strict label-location training, the \method{}-versus-supervised differences are $-0.20$ points on ACM and $-0.47$ on DBLP, and paired tests do not detect significant differences. Given the five-seed sample, this is treated as a protocol-sensitivity result rather than evidence of equivalence. The audit makes no privacy claim.

\section{Multi-Hop Capability}

The $K=1$ configuration exactly reproduces the main-text \method{} results: 85.54\% on ACM Hard and 90.25\% on DBLP Hard. Topology selection is rerun independently for each $K\in\{1,2,3\}$ using identical cached local predictors and unchanged selector defaults.

\begin{table*}[!t]
\centering
\scriptsize
\setlength{\tabcolsep}{4.0pt}
\caption{Consensus-depth sensitivity on Hard settings (Test@BestVal \%, mean $\pm$ standard deviation over five seeds). Global Top-$k$ is a $K$-independent centralized reference.}
\label{tab:supp-k-sensitivity}
\begin{tabular}{llccc}
\toprule
Dataset & Method & $K=1$ & $K=2$ & $K=3$ \\
\midrule
ACM & Adaptive Complementarity & $76.74\pm5.19$ & $76.51\pm5.29$ & $76.08\pm5.26$ \\
ACM & Adaptive Pairwise & $76.41\pm4.57$ & $76.34\pm4.65$ & $75.98\pm5.09$ \\
ACM & Full Mesh & $75.52\pm5.04$ & $75.32\pm5.10$ & $75.12\pm5.11$ \\
ACM & Global Top-$k$ & $85.50\pm2.78$ & -- & -- \\
ACM & \method{} & $85.54\pm2.91$ & $85.17\pm3.04$ & $85.83\pm2.56$ \\
\midrule
DBLP & Adaptive Complementarity & $87.32\pm1.60$ & $85.60\pm1.57$ & $84.57\pm2.07$ \\
DBLP & Adaptive Pairwise & $87.91\pm1.34$ & $87.32\pm1.33$ & $86.71\pm1.07$ \\
DBLP & Full Mesh & $88.01\pm1.45$ & $87.84\pm1.49$ & $87.54\pm1.57$ \\
DBLP & Global Top-$k$ & $90.57\pm1.04$ & -- & -- \\
DBLP & \method{} & $90.25\pm1.14$ & $90.15\pm1.32$ & $90.34\pm1.13$ \\
\bottomrule
\end{tabular}
\end{table*}

Across ACM Hard, \method{} obtains 85.54\%, 85.17\%, and 85.83\% for $K=1,2,3$, while mean $K$-hop reachable peers increase from 1.67 to 2.17 and 2.31. Across DBLP Hard, the corresponding accuracies are 90.25\%, 90.15\%, and 90.34\%, while mean reachable peers increase from 1.67 to 2.17 and 2.15. Strict multi-hop expansion occurs for 33.3\%/33.3\% of parties on ACM and 36.0\%/32.0\% on DBLP for $K=2/3$.

The framework is therefore not restricted to pairwise-only influence: increasing $K$ enables multi-hop propagation, although the $K=1$ headline configuration itself uses only direct-neighbor information. Deeper consensus does not produce a clear accuracy gain here. Because peer communication grows linearly with $K$, we retain $K=1$ as the lower-communication default.

\section{Efficiency and Scalability}

\paragraph{Deployment communication.}
Table~\ref{tab:supp-communication} separates peer exchange from readout payload. The active-readout configuration counts both terms; party-local readout incurs no additional global readout collection. Under the benchmark accounting, \method{} reduces total deployment communication from 2.04M to 0.15M scalars relative to Full Mesh. HGB and MovieLens communication totals should not be mixed numerically because they use different target counts and task protocols. 

\begin{table}[!t]
\centering
\footnotesize
\caption{ACM Main benchmark communication accounting (scalars).}
\label{tab:supp-communication}
\begin{tabular}{lrrr}
\toprule
Method & Peer & Readout payload & Total \\
\midrule
Global Reliability & 0 & 136,125 & 136,125 \\
Global Top-$k$ & 0 & 45,375 & 45,375 \\
Full Mesh & 1,905,750 & 136,125 & 2,041,875 \\
\method{} & 90,750 & 61,710 & 152,460 \\
\bottomrule
\end{tabular}
\end{table}

\begin{figure*}[!t]
\centering
\includegraphics[width=0.8\textwidth]{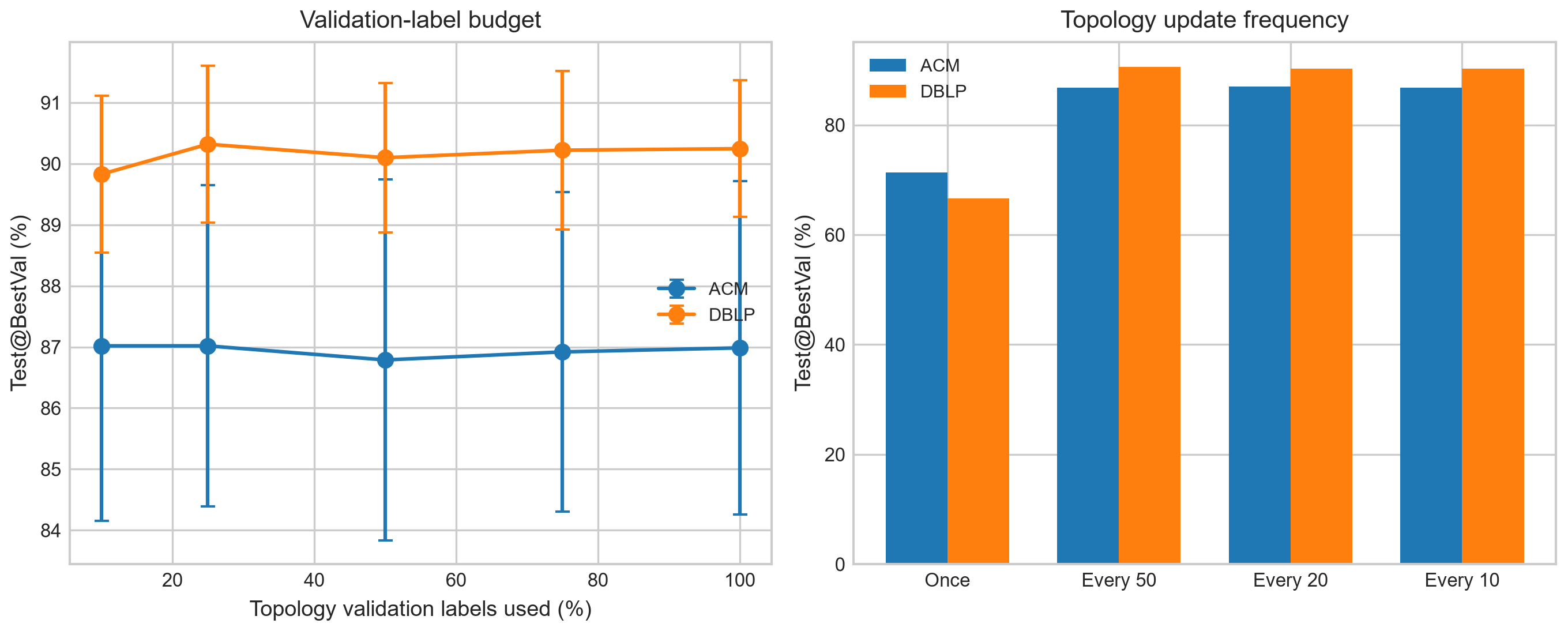}
\caption{Validation-label budget and topology-update frequency under active-party topology selection.}
\label{fig:supp-label-budget}
\end{figure*}

\paragraph{Topology-label budget and update frequency.}
Figure~\ref{fig:supp-label-budget} shows the control-side trade-off. Using fewer topology labels or refreshing less frequently reduces control traffic. The audited 10\%-label and 50-epoch configurations do not differ significantly from their defaults after Holm correction; these are interpreted as sensitivity checks rather than evidence of equivalence.

\paragraph{Party-count scalability.}
Table~\ref{tab:supp-scalability} shows that selected graphs remain near five links from 5 to 30 parties, while candidate evaluations and topology-selection time grow much faster. Sparse deployment therefore scales differently from the current selector: exhaustive candidate scoring, rather than deployment communication, is the principal bottleneck. A concrete mitigation is a two-stage selector that ranks feasible edges with a cheap edge-local score and reruns whole-graph consensus only for the top-$M$ shortlist. This is an algorithmic path, not an evaluated result in the present paper; a pruning accuracy--time curve is therefore future work. Complementary studies of decentralized training highlight the importance of separating population growth, data allocation, and communication capacity \citep{liang2026scaling}; our analysis instead isolates the scaling behavior of topology selection and prediction-space deployment.

\begin{table}[!t]
\centering
\footnotesize
\caption{ACM Hard party-count scalability with a fixed 20\% useful-party ratio. Evals and time are cumulative over 15 refreshes per run (epochs 20--300).}
\label{tab:supp-scalability}
\begin{tabular}{rrrrrr}
\toprule
Parties & Useful & Test@BestVal & Links & Evals & Time (s) \\
\midrule
5  & 1 & $82.73\pm1.64$ & 5.0 & 617 & 0.81 \\
10 & 2 & $84.32\pm0.96$ & 5.0 & 3,560 & 5.21 \\
15 & 3 & $86.26\pm2.35$ & 5.0 & 8,996 & 13.93 \\
20 & 4 & $88.11\pm1.17$ & 5.4 & 17,358 & 30.39 \\
30 & 6 & $87.87\pm2.20$ & 5.0 & 41,542 & 81.46 \\
\bottomrule
\end{tabular}
\end{table}

\section{Selector Sanity Checks}

\paragraph{Does collaboration emerge without a forced minimum?}
The headline configuration uses $m=5$, but collaboration does not depend on that quota. With $m=0$, the implementation permits the edgeless topology and accepts the first edge only when its validation gain clears $\tau$. Nevertheless, all five seeds on both Hard datasets select nonempty graphs.

\begin{table}[!t]
\centering
\scriptsize
\setlength{\tabcolsep}{3.0pt}
\caption{Minimum-link audit with $m=0$. Edge counts follow seeds 42--46; first-edge gains are validation-score improvements over the edgeless graph.}
\label{tab:supp-minlink-audit}
\begin{tabular}{lcccc}
\toprule
Dataset & Edges by seed & Mean & Empty seeds & First-edge gain \\
\midrule
ACM Hard & 3, 3, 2, 2, 3 & 2.6 & 0/5 & $[0.0480,\,0.1821]$ \\
DBLP Hard & 3, 3, 4, 3, 2 & 3.0 & 0/5 & $[0.0284,\,0.0407]$ \\
\bottomrule
\end{tabular}
\end{table}

Thus, nonempty sparse collaboration emerges even when the selector is allowed to return no edges.

\begin{figure*}[!t]
\centering
\includegraphics[width=0.4\textwidth]{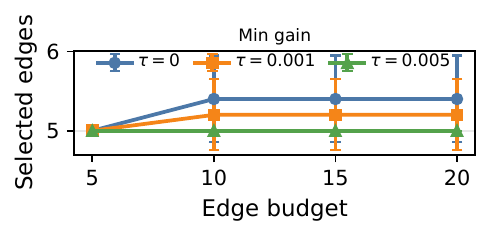}\hfill
\includegraphics[width=0.4\textwidth]{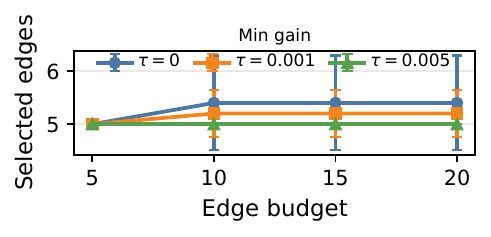}
\caption{Selected-edge diagnostics for edge-budget sweeps on ACM and DBLP.}
\label{fig:supp-edge-budget}
\end{figure*}

\paragraph{Does a larger budget force density?}
Figure~\ref{fig:supp-edge-budget} varies the edge budget and gain threshold. Increasing the budget does not force the selected graph to become dense: $B$ acts as an upper bound, while $\tau$ controls validation-gain stopping.

Together, these checks show that the observed sparse graphs are not merely an artifact of a compulsory minimum or a fixed edge quota.

\section{Statistical Reporting}

All primary HGB and MovieLens results use seeds 42--46. Reported mean--dispersion summaries report sample standard deviations over five seeds. We treat the same-state peer-exchange intervention as the primary mechanism test. Budget, depth, degree, and selector-sanity sweeps are exploratory robustness analyses; their non-significant results are not used as confirmatory evidence of equivalence. Paired tests compare methods or protocol variants under shared seeds and matched experimental conditions. The HGB analysis reports paired $t$-tests, Wilcoxon signed-rank tests, 95\% confidence intervals, paired Cohen's $d_z$, and Holm correction. With five seeds, confidence intervals and effect sizes should be read alongside $p$-values rather than as standalone guarantees.

The primary mechanism inference is the same-state peer-exchange intervention. Active differences are small and non-significant ($p=.3046/.1778$ on ACM/DBLP), whereas all-party local-mean improvements are 1.85 and 2.67 points with paired $p=.002244$ and $6.677\times10^{-5}$. Same-cardinality subset baselines match or slightly exceed \method{} in mean active accuracy, but paired accuracy differences are not significant; their communication reductions relative to \method{} are strongly significant. The direct degree-factor effects are also small ($p=.08016/.298$). These results support an interface-dependent mechanism claim rather than a universal graph-necessity claim.

For the ACM Hard alignment study, the primary paired comparison is Reliability-Selected Project-and-Mean minus \method{}: $-8.50$ points with 95\% CI $[-10.47,-6.54]$, paired $t$-test $p=2.76\times10^{-4}$, and win/tie/loss $0/0/5$. The useful-only latent result is an oracle diagnostic and is excluded from deployable-baseline claims. For MovieLens, the package contains paired per-seed AUC/communication deltas; the paper emphasizes the communication--accuracy trade-off rather than a large AUC margin.

The consensus-depth study is interpreted descriptively because predictive performance remains stable while $K$-hop reachability expands. For nested weak-party scaling, we emphasize paired mean differences, win/tie/loss counts, and the widening effect-size trend. With only five seeds, the minimum attainable two-sided exact Wilcoxon value under five nonzero differences is 0.0625, so non-significance is not interpreted as evidence against the observed trend.

\section{Reproducibility Notes}

\paragraph{HGB construction and cache use.}
The HGB cached core, active-party validation, label-budget, topology-frequency, label-location-training, scalability, and selector-sanity studies use seed-dependent shuffled useful/noisy positions. All parties retain the same aligned target nodes, labels, and dataset-level train/validation/test split. Useful parties use the stated metapath/KNN views. For each weak/noisy party, private feature rows are permuted with a seed-specific permutation, zero-mean Gaussian noise of scale $1.0$ is added, and the private graph is replaced by an independently sampled random graph with configured degree $4$. Party identities are reshuffled again per seed. Protocol sweeps that do not retrain local models reuse the same cached local trajectories as the core; strict label-location training and scalability use dedicated caches.

\paragraph{MovieLens leakage control.}
The MovieLens suite uses the GroupLens MovieLens 1M release (\texttt{ml-1m.zip}). Targets are observed rating rows rather than unobserved user--item pairs. Ratings $\ge4$ are positive, ratings $1$--$3$ are negative, and no negative sampling is performed. Rows are ordered by \texttt{(timestamp, user\_id, movie\_id)} and split chronologically into 70\%/10\%/20\% train/validation/test partitions. Matrix factorization, all local predictors, popularity, mean-rating, positive-rate and count statistics, and timestamp-normalization statistics are fit on training rows only. Validation labels are used only for reliability estimation and topology selection; test labels are used only for final reporting.

\paragraph{Audited default configuration.}
All 90 audited HGB headline rows resolve to $m=5$, $\tau=0.001$, $B=15$, $d_{\max}=2$, $K=1$, and self-weight $\eta=0.85$. Consensus and active readout use $\bar r_i=\max(r_i,10^{-3})$ with reliability exponent $1.0$. Active readout additionally multiplies by $(\deg_E(i)+1)^{0.5}$ before normalization, uses non-isolated parties whenever $E\neq\emptyset$, and falls back to all parties only for the edgeless topology. The active party receives no special term.

\paragraph{Evaluation state and topology provenance.}
The paper evaluation replays \texttt{probs\_val\_epochs}/\texttt{probs\_test\_epochs}, refreshes adaptive topology every 20 epochs, and records same-epoch test performance whenever validation improves. It reproduces all ten ACM/DBLP Hard headline runs within float32/CPU tolerance. A historical metadata field stored final/last-refresh rather than best-validation edge identities. Headline metrics and edge counts are unaffected; all mechanism analyses use replayed best-validation states.

\paragraph{Mechanism-audit controls.}
The $K=0$, fixed-state exchange, fixed-topology trajectory, degree-weighting, and same-cardinality subset analyses reuse the same local prediction trajectories and labels. Same-state interventions hold the epoch, topology, participant set, degree vector, reliability vector, and prediction snapshot fixed except for the explicitly ablated component. Direct subset baselines set $q=|\mathcal{S}(E)|$ from the corresponding default topology state and use validation labels only for ranking or greedy subset selection; test values are evaluated only after selection.

\paragraph{Alignment-reference controls.}
The ACM Hard alignment suite uses fresh frozen local predictors and therefore remains separate from the historical cached-core tables. All 75 hidden-export equivalence checks pass. The focused comparison includes all-party and reliability-selected latent-fusion references plus a useful-only oracle diagnostic. Additional failed gated/concatenation variants are preserved in the submitted package.

\paragraph{Code availability and environment boundary.}
The available repository and archived outputs document the evaluated protocols. The final replay records cache and split fingerprints, a pre-test lock and SHA-256 manifests. Public availability of every generation path and all historical caches is not established. The repository is \url{https://github.com/YinKuanL/TA-DVFG}.

\paragraph{Computing environment.}
A later archived CPU environment snapshot records Windows 11 build 22631, Intel Core i7-12700H, 31.64 GB RAM, Python 3.14.0 and PyTorch 2.12.1+cpu. This snapshot does not establish the original timing environment: historical scalability logs report CUDA, with exact GPU and software versions unavailable. The final cache-only replay used CPU NumPy 2.3.5, Python 3.12.16, Windows 11, four workers and one OpenBLAS thread per worker. No local models were retrained.

\paragraph{Code paths.}
MovieLens is implemented by \path{experiments/movielens/run_movielens_tadvfg.py} together with the preparation, plotting, 15-party aggregation, and packaging scripts under \path{experiments/movielens/} and \path{models/movielens_parties.py}. Consensus-depth sensitivity is implemented by \path{experiments/run_k_sensitivity.py}; nested weak-party scaling by \path{experiments/run_nested_weak_scaling.py}. The submitted package contains raw CSV/JSON outputs, figure scripts, supplementary diagnostics, and a usage README.

Across all regimes, \method{} should be read as an inference-stage topology/readout mechanism. It avoids centralized hidden-representation fusion and uses sparse P2P prediction exchange, while active readout may still collect post-consensus predictions. Graph learning is not required for the active-only interface, where direct subset selection provides similar or higher mean accuracy at lower communication; sparse peer exchange can improve local predictions, but broadcast and recipient-specific mixtures can be stronger. The method is not a fully serverless end-to-end VFGL protocol and not a formal privacy mechanism.

\section{Additional Controlled Deployment and Statistical Audits}\label{app:closure}
\label{sec:final-closure}
The following post-submission studies use the original frozen predictors and retain the accepted algorithm. They address the relative value of whole-graph scoring, recipient-specific alternatives, central broadcast, statistical uncertainty and communication accounting. They are separate from the historical active-readout benchmarks; their strict-label training, objectives, degree caps, validation split and refresh schedule must not be conflated with the original cached core. All additional inferences are exploratory, with five paired seeds.

\subsection{Common-ceiling protocol}
The final replay uses ACM Hard and DBLP Hard, seeds 42--46, 15 parties and three useful predictors per seed. The strict label-location trajectories contain 300 epochs of predictions. Cache and split fingerprints are verified against the September audit. Reliability and policy fitting use a stratified half of validation targets; the complement scores checkpoints. ACM uses 302/302 and DBLP 404/406 topology/checkpoint targets. At epochs 1,20,40,...,300, policies are fitted on the first half and held until the next refresh; reliability is recomputed each epoch. Every method independently selects its earliest maximum checkpoint score. All ten seed plans are hashed and locked before test evaluation. The replay reproduces 960 historical loose-ceiling refresh checks and 60 checkpoint choices for the three original selectors. No new predictor training occurs.

The ten ceilings are $b\in\{0,8,12,16,20,24,28,32,40,45\}$ blocks. A block is one $M\times C$ probability matrix for the complete target universe: $M=3025,C=3$ on ACM and $M=4057,C=4$ on DBLP. Accuracy is evaluated only on the held-out test subset (607 and 814 targets, respectively). This charges full-universe deployment rather than only held-out rows. All methods face a common \emph{upper bound} $bMC$; none pads unused capacity. For a peer policy, local deployment costs $2|E|MC$ at $K=1$; joint adds $|S(E)|MC$ for nonempty graphs. The local active diagnostic is the host's delivered local prediction, not an additional aggregate. For a central policy with contributors $Q$ and recipients $R$, logical cost is $(|Q|+|R|)MC$. Coordinator-local consumption is included in logical counts, but creates no physical link. An empty policy delivers the standalone host and local predictions with zero inference payload. The September selector retains its original empty-graph validation anchor (the all-party vote), which differs from the zero-communication deployed joint fallback. This historical construction choice is preserved rather than retroactively optimized.

Protocol A permits unrestricted direct collection and broadcast at the fixed active party (party 0 in the code); peer links retain the original edge and degree caps. Protocol B imposes at most 15 edges and degree three on the union of all distinct non-self peer, collection and delivery links. A link can carry multiple operations, each charged separately. The coordinator can connect to at most three remote parties directly, and can consume its own prediction; consequently at most four distinct recipients are served by this star. This is a direct-link boundary only, not a theorem about routing.

\paragraph{Graph selectors.}
\method{}, Adaptive Pairwise and Adaptive Complementarity preserve the September scoring and gain stop ($K=1$, $\eta=.85$, $B=15$, $d_{\max}=3$, $m=5$, $\tau=.001$), filtering feasible insertions by ceiling and protocol. The last two use fixed edge rankings, evaluate the first feasible ranked edge, and share the gain stop. Infeasibility can terminate below $m$.

\paragraph{Recipient-oriented selection.}
For each recipient $i$ and candidate sender $j$, let
\[
 g_{ij}(a)=\mathcal M((1-a)P_i+aP_j,y)-\mathcal M(P_i,y)
\]
on topology-validation targets. Best Neighbor searches $j\ne i$ at $a=.15$; Best Neighbor + Mix searches $a\in\{.25,.5,.75,1\}$ as well as abstention ($a=0$). The best positive-gain proposal per recipient is chosen, breaking ties by smaller weight, higher sender reliability, then lower sender index. Proposals enter in descending gain order, ties by recipient and sender indices. Admission respects the same undirected link/degree/ceiling constraints; reciprocal requests reuse a link. Rejected or nonpositive requests abstain. Both directions are charged per admitted link, even if one is unused. Only recipients with accepted proposals alter predictions. Joint readout uses the original reliability-degree weighting of connected parties. This comparator changes the mixing class as well as selection.

\paragraph{Central broadcast.}
The coordinator constructs reliability-weighted probability aggregates from prefixes of a descending reliability ranking or a greedy validation-accuracy ensemble order. Under B, host-including prefixes are also considered. For each candidate prefix, direct delivery replaces recipient predictions with the aggregate; the mixture alternative tests the same five weights (including zero), using the union of prefix families. Recipients are ranked by positive validation gain and admitted subject to payload and link slots. Contributor count, delivery set and weights are chosen for the specified objective on the topology half. For joint deployment the aggregate at the host supplies the active output; local utility includes every party, including unserved parties. A policy may abstain. This finite prefix search is not an exhaustive subset optimization. The no-collaboration baseline independently selects its validation-best standalone checkpoint.

\subsection{Matched capacity results}
\begin{figure*}[t]
\centering
\includegraphics[width=\textwidth]{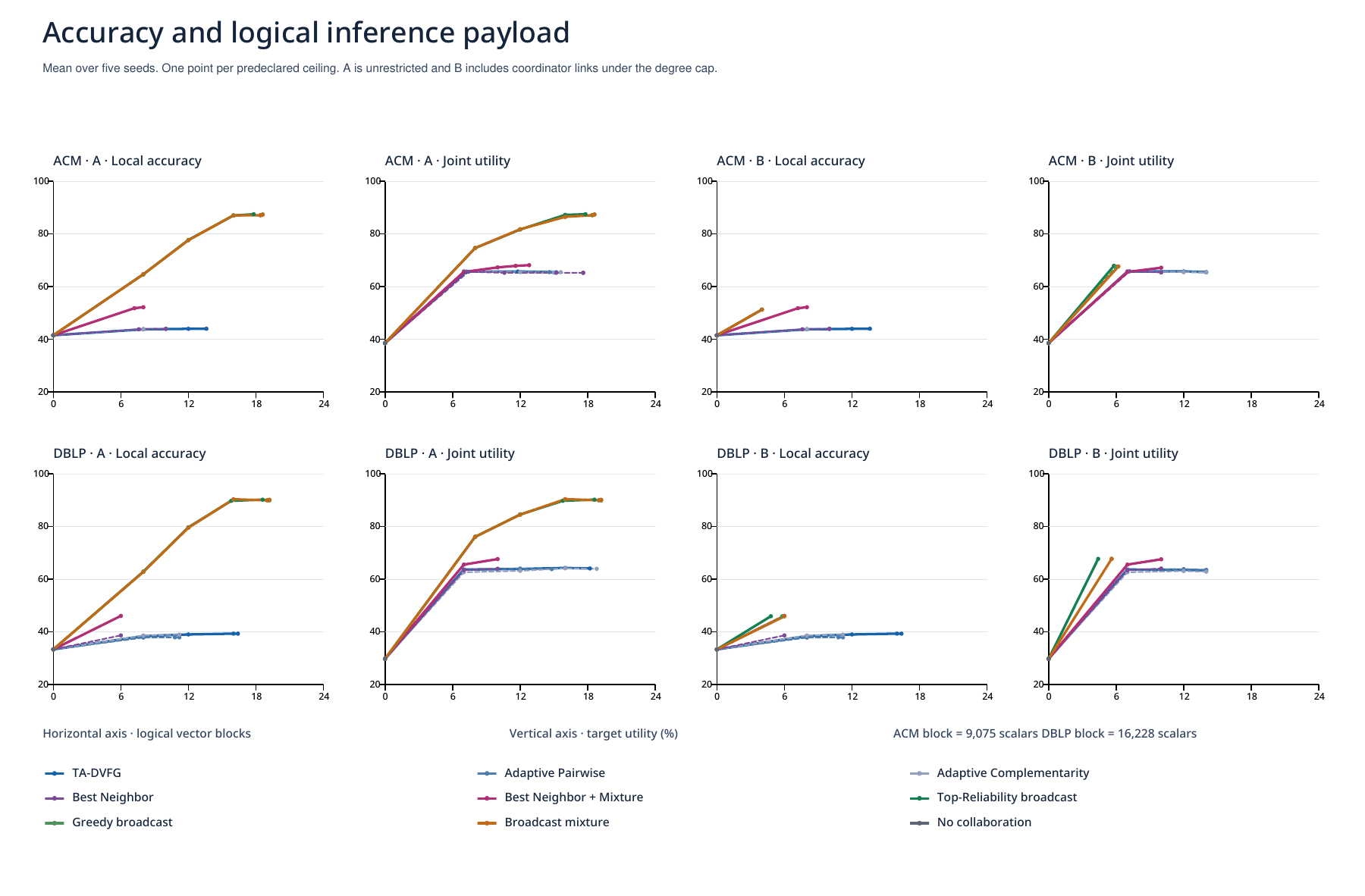}
\caption{Mean achieved logical payload and target utility over the ten common ceilings. Lines connect each method's operating points in ceiling order; these are descriptive comparisons, not a continuous feasible frontier.}
\label{fig:closure-curves}
\end{figure*}

Tables~\ref{tab:closure-16} and \ref{tab:closure-45} present the historical sparse-region and loose-ceiling operating points; Figure~\ref{fig:closure-curves} shows every predeclared ceiling. All 3,600 evaluated method/seed/configuration rows comply with their ceiling and every B row satisfies the union degree and edge caps. The statistical unit is one seed, not a configuration. At every positive common ceiling, all three central variants have higher mean utility than \method{} in all four A dataset/objective panels. At 45 blocks, BN+Mix has higher mean utility than \method{} in all eight panels, and all five local seed differences favor BN+Mix. Its 8.17/6.74 pp local gains on ACM/DBLP coincide with mean payload reductions of 41.2/63.4\%. Under B, its mean local score is the highest of the tested policies, whereas partial broadcast is competitive for joint utility. In A, Top-Reliability broadcast gives local gains of 43.46/50.84 pp over \method{}. These findings do not imply universal dominance outside the tested grid. The fixed-weight Best Neighbor comparisons are much closer; whole-graph scoring improves DBLP local accuracy over Pairwise by 1.42 pp (95\% CI [0.78,2.06]) but the joint and complementarity comparisons are unresolved or protocol-dependent. No equal-achieved-payload superiority is claimed. Table~\ref{tab:closure-paired} gives the selected paired contrasts. Exact tests enumerate signs of nonzero midranks. With five nonzero pairs, the smallest two-sided exact $p$ is .0625. Intervals use four degrees of freedom and tests are exploratory without multiplicity adjustment.

The worst observed same-checkpoint party gain across the grid is $-1.35$ pp (Adaptive Pairwise, DBLP seed 45, party 0). BN+Mix has no harmed party-by-configuration rows in the observed grid, not a guarantee of safety on new data. Repeated configurations and parties are dependent.

\begin{table*}[t]
\centering\scriptsize
\setlength{\tabcolsep}{3pt}
\caption{Common 16-block ceiling: target utility in percent (mean $\pm$ sample SD) and mean achieved blocks in parentheses. Each row uses five seeds.}
\label{tab:closure-16}
\begin{tabular}{llrrrr}
\toprule
&&\multicolumn{2}{c}{ACM Hard}&\multicolumn{2}{c}{DBLP Hard}\\
\cmidrule(lr){3-4}\cmidrule(lr){5-6}
Protocol & Method & Local & Joint & Local & Joint \\
\midrule
A & No collaboration & $41.54\pm1.33\;(0.0)$ & $38.58\pm1.61\;(0.0)$ & $33.36\pm0.31\;(0.0)$ & $29.80\pm0.89\;(0.0)$ \\
 & Adaptive Pairwise & $43.93\pm0.29\;(10.0)$ & $65.51\pm1.30\;(14.6)$ & $37.91\pm0.58\;(11.2)$ & $63.83\pm0.93\;(14.8)$ \\
 & Adaptive Complementarity & $44.00\pm0.32\;(10.0)$ & $65.30\pm1.23\;(15.0)$ & $38.95\pm0.56\;(11.2)$ & $64.12\pm0.65\;(16.0)$ \\
 & Best Neighbor & $43.99\pm0.42\;(10.0)$ & $65.25\pm1.17\;(15.2)$ & $38.66\pm0.57\;(6.0)$ & $63.96\pm0.99\;(10.0)$ \\
 & Best Neighbor + Mix & $52.19\pm2.47\;(8.0)$ & $67.88\pm1.86\;(11.6)$ & $46.07\pm0.58\;(6.0)$ & $67.63\pm1.07\;(10.0)$ \\
 & Top-Reliability broadcast & $87.00\pm1.94\;(16.0)$ & $87.23\pm1.88\;(16.0)$ & $89.73\pm1.38\;(15.8)$ & $89.74\pm1.38\;(15.8)$ \\
 & Greedy broadcast & $87.06\pm1.89\;(16.0)$ & $86.49\pm2.06\;(16.0)$ & $90.16\pm1.44\;(16.0)$ & $90.18\pm1.44\;(16.0)$ \\
 & Broadcast mixture & $87.03\pm1.92\;(16.0)$ & $86.49\pm2.06\;(16.0)$ & $90.33\pm1.38\;(16.0)$ & $90.36\pm1.37\;(16.0)$ \\
 & \method{} & $44.02\pm0.45\;(13.6)$ & $65.47\pm1.41\;(15.2)$ & $39.34\pm0.59\;(16.0)$ & $64.27\pm0.83\;(16.0)$ \\
\midrule
B & No collaboration & $41.54\pm1.33\;(0.0)$ & $38.58\pm1.61\;(0.0)$ & $33.36\pm0.31\;(0.0)$ & $29.80\pm0.89\;(0.0)$ \\
 & Adaptive Pairwise & $43.93\pm0.29\;(10.0)$ & $65.44\pm1.05\;(14.0)$ & $37.91\pm0.58\;(11.2)$ & $63.52\pm0.71\;(14.0)$ \\
 & Adaptive Complementarity & $44.00\pm0.32\;(10.0)$ & $65.44\pm1.05\;(14.0)$ & $38.95\pm0.56\;(11.2)$ & $62.84\pm0.83\;(14.0)$ \\
 & Best Neighbor & $43.99\pm0.42\;(10.0)$ & $65.39\pm1.21\;(10.0)$ & $38.66\pm0.57\;(6.0)$ & $64.04\pm0.87\;(10.0)$ \\
 & Best Neighbor + Mix & $52.19\pm2.47\;(8.0)$ & $67.18\pm1.43\;(10.0)$ & $46.07\pm0.58\;(6.0)$ & $67.55\pm1.10\;(10.0)$ \\
 & Top-Reliability broadcast & $51.28\pm1.52\;(4.0)$ & $67.90\pm1.25\;(5.8)$ & $45.95\pm0.55\;(4.8)$ & $67.70\pm1.08\;(4.4)$ \\
 & Greedy broadcast & $51.28\pm1.52\;(4.0)$ & $67.58\pm1.61\;(6.0)$ & $45.91\pm0.57\;(5.8)$ & $67.72\pm1.31\;(5.6)$ \\
 & Broadcast mixture & $51.27\pm1.44\;(4.0)$ & $67.65\pm1.59\;(6.2)$ & $45.91\pm0.57\;(6.0)$ & $67.73\pm1.32\;(5.6)$ \\
 & \method{} & $44.02\pm0.45\;(13.6)$ & $65.51\pm1.03\;(14.0)$ & $39.34\pm0.59\;(16.0)$ & $63.36\pm1.02\;(14.0)$ \\
\bottomrule
\end{tabular}
\end{table*}
\begin{table*}[t]
\centering\footnotesize
\setlength{\tabcolsep}{3pt}
\caption{Common 45-block ceiling: target utility in percent (mean $\pm$ sample SD) and mean achieved blocks in parentheses. Each row uses five seeds.}
\label{tab:closure-45}
\begin{tabular}{llrrrr}
\toprule
&&\multicolumn{2}{c}{ACM Hard}&\multicolumn{2}{c}{DBLP Hard}\\
\cmidrule(lr){3-4}\cmidrule(lr){5-6}
Protocol & Method & Local & Joint & Local & Joint \\
\midrule
A & No collaboration & $41.54\pm1.33\;(0.0)$ & $38.58\pm1.61\;(0.0)$ & $33.36\pm0.31\;(0.0)$ & $29.80\pm0.89\;(0.0)$ \\
 & Adaptive Pairwise & $43.93\pm0.29\;(10.0)$ & $65.51\pm1.30\;(14.6)$ & $37.91\pm0.58\;(11.2)$ & $63.83\pm0.93\;(14.8)$ \\
 & Adaptive Complementarity & $44.00\pm0.32\;(10.0)$ & $65.48\pm1.15\;(15.6)$ & $38.95\pm0.56\;(11.2)$ & $63.95\pm0.92\;(18.8)$ \\
 & Best Neighbor & $43.99\pm0.42\;(10.0)$ & $65.26\pm0.88\;(17.6)$ & $38.66\pm0.57\;(6.0)$ & $63.96\pm0.99\;(10.0)$ \\
 & Best Neighbor + Mix & $52.19\pm2.47\;(8.0)$ & $68.15\pm2.07\;(12.8)$ & $46.07\pm0.58\;(6.0)$ & $67.63\pm1.07\;(10.0)$ \\
 & Top-Reliability broadcast & $87.48\pm2.18\;(17.8)$ & $87.48\pm2.18\;(17.8)$ & $90.17\pm1.29\;(18.6)$ & $90.17\pm1.29\;(18.6)$ \\
 & Greedy broadcast & $87.38\pm2.17\;(18.6)$ & $87.38\pm2.17\;(18.6)$ & $89.90\pm1.14\;(19.2)$ & $89.90\pm1.14\;(19.2)$ \\
 & Broadcast mixture & $87.32\pm2.15\;(18.6)$ & $87.35\pm2.16\;(18.6)$ & $90.14\pm1.56\;(19.2)$ & $90.15\pm1.56\;(19.2)$ \\
 & \method{} & $44.02\pm0.45\;(13.6)$ & $65.47\pm1.41\;(15.2)$ & $39.33\pm0.60\;(16.4)$ & $64.07\pm1.01\;(18.2)$ \\
\midrule
B & No collaboration & $41.54\pm1.33\;(0.0)$ & $38.58\pm1.61\;(0.0)$ & $33.36\pm0.31\;(0.0)$ & $29.80\pm0.89\;(0.0)$ \\
 & Adaptive Pairwise & $43.93\pm0.29\;(10.0)$ & $65.44\pm1.05\;(14.0)$ & $37.91\pm0.58\;(11.2)$ & $63.52\pm0.71\;(14.0)$ \\
 & Adaptive Complementarity & $44.00\pm0.32\;(10.0)$ & $65.44\pm1.05\;(14.0)$ & $38.95\pm0.56\;(11.2)$ & $62.84\pm0.83\;(14.0)$ \\
 & Best Neighbor & $43.99\pm0.42\;(10.0)$ & $65.39\pm1.21\;(10.0)$ & $38.66\pm0.57\;(6.0)$ & $64.04\pm0.87\;(10.0)$ \\
 & Best Neighbor + Mix & $52.19\pm2.47\;(8.0)$ & $67.18\pm1.43\;(10.0)$ & $46.07\pm0.58\;(6.0)$ & $67.55\pm1.10\;(10.0)$ \\
 & Top-Reliability broadcast & $51.28\pm1.52\;(4.0)$ & $67.90\pm1.25\;(5.8)$ & $45.95\pm0.55\;(4.8)$ & $67.70\pm1.08\;(4.4)$ \\
 & Greedy broadcast & $51.28\pm1.52\;(4.0)$ & $67.58\pm1.61\;(6.0)$ & $45.91\pm0.57\;(5.8)$ & $67.72\pm1.31\;(5.6)$ \\
 & Broadcast mixture & $51.27\pm1.44\;(4.0)$ & $67.65\pm1.59\;(6.2)$ & $45.91\pm0.57\;(6.0)$ & $67.73\pm1.32\;(5.6)$ \\
 & \method{} & $44.02\pm0.45\;(13.6)$ & $65.51\pm1.03\;(14.0)$ & $39.33\pm0.60\;(16.4)$ & $63.36\pm1.02\;(14.0)$ \\
\bottomrule
\end{tabular}
\end{table*}

\subsection{Structure at fixed state}
The separate September audit uses the same ten strict-label trajectories, with a matched TA-DVFG checkpoint for each objective. A random feasible control holds membership, edge count and cap fixed; a degree-preserving control additionally holds each individual degree fixed. The switch-chain can revisit valid graphs, and its samples are nested within each seed. The reported contrast subtracts the mean null utility within each seed, then averages the five seed contrasts. Both local-objective degree-preserving intervals exclude zero, but joint-objective intervals include zero. This isolates arrangement conditional on membership, degree, weights, checkpoint and the fixed mixing operator, rather than establishing global optimality.
\begin{table}[t]
\centering
\footnotesize
\caption{Learned minus mean rewired utility, pp [paired 95\% CI].}
\label{tab:rewire-final}
\resizebox{\columnwidth}{!}{%
\begin{tabular}{llrr}
\toprule
Data & Obj. & Random & Degree-pres.\\
\midrule
ACM & Local & 1.80 [0.86,2.74] & 0.90 [0.35,1.45]\\
ACM & Joint & 1.30 [0.85,1.76] & 0.07 [$-$0.07,0.20]\\
DBLP & Local & 3.34 [2.69,3.99] & 0.77 [0.49,1.04]\\
DBLP & Joint & 1.61 [1.16,2.06] & 0.18 [$-$0.17,0.53]\\
\bottomrule
\end{tabular}%
}
\end{table}

\newpage

\subsection{MovieLens uncertainty and corrections}
The five-party leakage-safe seed rows reproduce the submitted headline means. Table~\ref{tab:movie-paired-final} reports paired contrasts. The exact test against Full Mesh does not reach .05, although the unadjusted paired $t$-test gives $p=.0258$. With five shared-split seeds, the result supports a communication--accuracy trade-off rather than robust predictive superiority. All methods use the same chronological 700,146/100,021/200,042 train/validation/test split sizes, with $C=2$. The five-party setting uses $B=6,m=k=2$; the fifteen-party settings use $B=15,m=k=5$. Both use degree cap two, $\tau=0$, $K=1$, $\eta=.85$, eight training epochs and one final cached state/refresh. Validation reliability and selection use accuracy; test reports positive-class ROC-AUC. The previously reported values for 15-party Main Full Mesh (0.7455), Hard Pairwise (0.7433), and Hard Full Mesh (0.7427) are corrected to 0.7457, 0.7440, and 0.7435 using the same verified leakage-safe experiment version. The exact original table input for those three cells was not recovered. TA-DVFG headline values are unchanged.

\subsection{Validation reuse, calibration and party-level variation}
A historical supervised HGB sensitivity study splits validation into reliability/topology and checkpoint halves. Shared minus split accuracy is 0.89 pp on ACM (95\% CI [$-1.62$,3.40]) and 0.20 pp on DBLP ([$-.36$,.75]); the intervals do not exclude meaningful degradation. MovieLens-5 shared minus split AUC is .0001 ([$-.0002$,.0004]), but a single cached checkpoint cannot test checkpoint independence. Three-way separation of reliability, topology and checkpoint fitting remains untested.

Historical temperature perturbations at $T=.7$ and $T=1.3$ give small or uncertain active-accuracy shifts; when reselecting, DBLP mean edge Jaccard similarity drops to .139 and .180 respectively. Accuracy stability therefore does not imply topology stability. The archived validation-fitted temperature variant lacks sufficient fitting details for a calibration guarantee. Held-out ECE, Brier score, NLL and calibration-aware reliability are not established. In the historical same-state HGB intervention, 32\% of all party observations improve on both datasets; 4.0/2.7\% are harmed and 64.0/65.3\% unchanged on ACM/DBLP. These percentages pool party observations descriptively; inferential intervals use seed means. The strict-label local objective has 16.0/5.3\% harmed observations in the September audit.

\subsection{Control costs and reproducibility boundary}
Historical party-count scalability counts 15 updates at epochs 20 through 300. At 5/30 parties, the cumulative selector times are 0.81/81.46 s and candidate counts 616.6/41,542; division by 15 gives average refresh times 0.054/5.431 s. Historical CUDA logs do not identify the exact GPU/software build. These are not observed individual refresh latencies. The separate December replay uses 16 updates including epoch 1. Its shared validation bank has $300N|V_{\mathrm{val}}|C$ scalars (8,154,000 ACM and 14,580,000 DBLP), split between policy fitting and checkpoint scoring. This shared bank is not incurred independently for each ceiling or method. CPU per-configuration selector timings exclude shared candidate scoring and use memoization; they must not be treated as isolated end-to-end times. Topology-delivery signals, measured network transport, and live latency remain unavailable. The original training pipelines were not rerun. The archived-input runner, lock, per-seed tables, communication decomposition and manifest document a cache-only replay, not an independently re-trained end-to-end deployment. The exact historical 15-party table source and some public generation paths remain unresolved.

\begin{table*}[t]
\centering\footnotesize
\setlength{\tabcolsep}{3pt}
\caption{Paired target-utility differences (\method{} minus comparator, pp) at 45 blocks; paired 95\% Student-$t$ intervals, five seeds. Exact signed-rank tests are unadjusted.}
\label{tab:closure-paired}
\begin{tabular}{lllrrrr}
\toprule
Dataset & Protocol & Objective & Comparator & Difference [95\% CI] & Exact $p$ & W/T/L \\
\midrule
ACM & A & Local & Adaptive Pairwise & $+0.09$ [-0.24, +0.41] & 0.8125 & 2/0/3 \\
 &  &  & Adaptive Complementarity & $+0.02$ [-0.20, +0.23] & 1.0000 & 2/0/3 \\
 &  &  & Best Neighbor & $+0.03$ [-0.18, +0.23] & 0.6250 & 3/0/2 \\
 &  &  & Best Neighbor + Mix & $-8.17$ [-10.82, -5.52] & 0.0625 & 0/0/5 \\
 &  &  & Top-Reliability broadcast & $-43.46$ [-45.75, -41.17] & 0.0625 & 0/0/5 \\
 &  &  & Broadcast mixture & $-43.30$ [-45.42, -41.18] & 0.0625 & 0/0/5 \\
\midrule
ACM & A & Joint & Adaptive Pairwise & $-0.04$ [-0.41, +0.33] & 0.8125 & 2/0/3 \\
 &  &  & Adaptive Complementarity & $-0.02$ [-0.59, +0.55] & 1.0000 & 3/0/2 \\
 &  &  & Best Neighbor & $+0.21$ [-1.02, +1.44] & 0.6250 & 3/0/2 \\
 &  &  & Best Neighbor + Mix & $-2.68$ [-3.96, -1.40] & 0.0625 & 0/0/5 \\
 &  &  & Top-Reliability broadcast & $-22.01$ [-23.49, -20.53] & 0.0625 & 0/0/5 \\
 &  &  & Broadcast mixture & $-21.88$ [-23.00, -20.77] & 0.0625 & 0/0/5 \\
\midrule
ACM & B & Local & Adaptive Pairwise & $+0.09$ [-0.24, +0.41] & 0.8125 & 2/0/3 \\
 &  &  & Adaptive Complementarity & $+0.02$ [-0.20, +0.23] & 1.0000 & 2/0/3 \\
 &  &  & Best Neighbor & $+0.03$ [-0.18, +0.23] & 0.6250 & 3/0/2 \\
 &  &  & Best Neighbor + Mix & $-8.17$ [-10.82, -5.52] & 0.0625 & 0/0/5 \\
 &  &  & Top-Reliability broadcast & $-7.26$ [-8.62, -5.91] & 0.0625 & 0/0/5 \\
 &  &  & Broadcast mixture & $-7.25$ [-8.53, -5.96] & 0.0625 & 0/0/5 \\
\midrule
ACM & B & Joint & Adaptive Pairwise & $+0.07$ [-0.08, +0.22] & 0.2500 & 3/2/0 \\
 &  &  & Adaptive Complementarity & $+0.07$ [-0.08, +0.22] & 0.2500 & 3/2/0 \\
 &  &  & Best Neighbor & $+0.13$ [-0.38, +0.63] & 0.6250 & 3/0/2 \\
 &  &  & Best Neighbor + Mix & $-1.67$ [-2.21, -1.12] & 0.0625 & 0/0/5 \\
 &  &  & Top-Reliability broadcast & $-2.39$ [-3.31, -1.47] & 0.0625 & 0/0/5 \\
 &  &  & Broadcast mixture & $-2.14$ [-3.04, -1.23] & 0.0625 & 0/0/5 \\
\midrule
DBLP & A & Local & Adaptive Pairwise & $+1.42$ [+0.78, +2.06] & 0.0625 & 5/0/0 \\
 &  &  & Adaptive Complementarity & $+0.38$ [-0.28, +1.05] & 0.1875 & 4/0/1 \\
 &  &  & Best Neighbor & $+0.67$ [+0.05, +1.30] & 0.0625 & 5/0/0 \\
 &  &  & Best Neighbor + Mix & $-6.74$ [-7.59, -5.88] & 0.0625 & 0/0/5 \\
 &  &  & Top-Reliability broadcast & $-50.84$ [-52.47, -49.20] & 0.0625 & 0/0/5 \\
 &  &  & Broadcast mixture & $-50.81$ [-52.80, -48.82] & 0.0625 & 0/0/5 \\
\midrule
DBLP & A & Joint & Adaptive Pairwise & $+0.25$ [-0.06, +0.56] & 0.1250 & 4/0/1 \\
 &  &  & Adaptive Complementarity & $+0.13$ [-0.06, +0.31] & 0.1875 & 4/0/1 \\
 &  &  & Best Neighbor & $+0.11$ [-0.37, +0.59] & 0.8125 & 2/0/3 \\
 &  &  & Best Neighbor + Mix & $-3.56$ [-4.14, -2.97] & 0.0625 & 0/0/5 \\
 &  &  & Top-Reliability broadcast & $-26.10$ [-26.82, -25.38] & 0.0625 & 0/0/5 \\
 &  &  & Broadcast mixture & $-26.07$ [-26.84, -25.30] & 0.0625 & 0/0/5 \\
\midrule
DBLP & B & Local & Adaptive Pairwise & $+1.42$ [+0.78, +2.06] & 0.0625 & 5/0/0 \\
 &  &  & Adaptive Complementarity & $+0.38$ [-0.28, +1.05] & 0.1875 & 4/0/1 \\
 &  &  & Best Neighbor & $+0.67$ [+0.05, +1.30] & 0.0625 & 5/0/0 \\
 &  &  & Best Neighbor + Mix & $-6.74$ [-7.59, -5.88] & 0.0625 & 0/0/5 \\
 &  &  & Top-Reliability broadcast & $-6.62$ [-7.43, -5.80] & 0.0625 & 0/0/5 \\
 &  &  & Broadcast mixture & $-6.57$ [-7.43, -5.72] & 0.0625 & 0/0/5 \\
\midrule
DBLP & B & Joint & Adaptive Pairwise & $-0.16$ [-0.63, +0.31] & 0.6250 & 2/1/2 \\
 &  &  & Adaptive Complementarity & $+0.53$ [-0.02, +1.07] & 0.1250 & 4/0/1 \\
 &  &  & Best Neighbor & $-0.68$ [-1.17, -0.18] & 0.0625 & 0/0/5 \\
 &  &  & Best Neighbor + Mix & $-4.19$ [-4.91, -3.46] & 0.0625 & 0/0/5 \\
 &  &  & Top-Reliability broadcast & $-4.34$ [-4.98, -3.70] & 0.0625 & 0/0/5 \\
 &  &  & Broadcast mixture & $-4.37$ [-5.05, -3.68] & 0.0625 & 0/0/5 \\
\bottomrule
\end{tabular}
\end{table*}

\begin{table*}[t]
\centering\small
\caption{MovieLens-5 paired AUC differences (\method{} minus comparator) and payload reductions from the recovered five seeds. Intervals and tests are exploratory.}
\label{tab:movie-paired-final}
\begin{tabular}{lrrrrr}
\toprule
Comparator & Mean difference [95\% CI] & Paired $t$ $p$ & Exact $p$ & W/T/L & Payload reduction\\
\midrule
Adaptive Pairwise & .000660 [$-$.000753,.002073] & .2646 & .3125 & 3/0/2 & 38.46\%\\
Full Mesh & .001905 [.000377,.003434] & .0258 & .0625 & 5/0/0 & 68.00\%\\
Global Top-$k$ & .002932 [.000898,.004966] & .0161 & .0625 & 5/0/0 & $-300$\%\\
Best Single & .011412 [.005135,.017689] & .0072 & .0625 & 5/0/0 & undefined\\
\bottomrule
\end{tabular}
\end{table*}

%% file: references.bib
@inproceedings{chen2022vfgnn,
 author={Chen, Chaochao and Zhou, Jun and Zheng, Longfei and Wu, Huiwen and Lyu, Lingjuan and Wu, Jia and Wu, Bingzhe and Liu, Ziqi and Wang, Li and Zheng, Xiaolin},
 title={{Vertically Federated Graph Neural Network for Privacy-Preserving Node Classification}},
 year={2022},
 booktitle={Proceedings of the Thirty-First International Joint Conference on Artificial Intelligence}
}

@article{ni2021fedvgcn,
 author={Ni, Xuanqiang and Xu, Xiaolong and Lyu, Lingjuan and Meng, Chang and Wang, Weiqiang},
 title={{A Vertical Federated Learning Framework for Graph Convolutional Network}},
 year={2021},
 journal={arXiv preprint arXiv:2106.11593}
}

@article{mai2023verfedgnn,
 author={Mai, Peihua and Pang, Yan},
 title={{Vertical Federated Graph Neural Network for Recommender System}},
 year={2023},
 journal={arXiv preprint arXiv:2303.05786}
}

@article{zhang2023glasu,
 author={Zhang, Xinyu and Hong, Mingyi and Chen, Jie},
 title={{GLASU: A Communication-Efficient Algorithm for Federated Learning with Vertically Distributed Graph Data}},
 year={2023},
 journal={arXiv preprint arXiv:2303.09531}
}

@inproceedings{he2022spreadgnn,
 author={He, Chaoyang and Ceyani, Ece and Balasubramanian, Karthik and Annavaram, Murali and Avestimehr, Salman},
 title={{SpreadGNN: Serverless Multi-task Federated Learning for Graph Neural Networks}},
 year={2022},
 booktitle={Proceedings of the AAAI Conference on Artificial Intelligence}
}

@inproceedings{pan2023lumos,
 author={Pan, Qi and Zhu, Yifei and Chu, Lingyang},
 title={{Lumos: Heterogeneity-Aware Federated Graph Learning over Decentralized Devices}},
 year={2023},
 booktitle={Proceedings of the IEEE International Conference on Data Engineering}
}

@article{guo2025dfedsst,
 author={Guo, Lianshuai and Yuan, Zhongzheng and Li, Xunkai and Zhu, Yinlin and Qu, Meixia and Wang, Wenyu},
 title={{DFed-SST: Building Semantic- and Structure-Aware Topologies for Decentralized Federated Graph Learning}},
 year={2025},
 journal={arXiv preprint arXiv:2508.11530}
}

@article{huertas2024devertifl,
 author={Huertas Celdran, Alberto and Feng, Chao and Banik, Sabyasachi and Bovet, Gerome and Martinez Perez, Gregorio and Stiller, Burkhard},
 title={{De-VertiFL: A Solution for Decentralized Vertical Federated Learning}},
 year={2024},
 journal={arXiv preprint arXiv:2410.06127}
}

@article{valdeira2023mtcd,
 author={Valdeira, Pedro and Chi, Yuejie and Soares, Carlos and Xavier, Joao},
 title={{A Multi-Token Coordinate Descent Method for Semi-Decentralized Vertical Federated Learning}},
 year={2023},
 journal={arXiv preprint arXiv:2309.09977}
}

@inproceedings{lian2017dpsgd,
 author={Lian, Xiangru and Zhang, Ce and Zhang, Huan and Hsieh, Cho-Jui and Zhang, Wei and Liu, Ji},
 title={{Can Decentralized Algorithms Outperform Centralized Algorithms? A Case Study for Decentralized Parallel Stochastic Gradient Descent}},
 year={2017},
 booktitle={Advances in Neural Information Processing Systems}
}

@article{lv2021hgb,
 author={Lv, Qitian and Ding, Ming and Liu, Qiang and Chen, Yuxiang and Feng, Wenzheng and He, Siming and Zhou, Chang and Jiang, Jianguo and Dong, Yuxiao and Tang, Jie},
 title={{Are We Really Making Much Progress? Revisiting, Benchmarking, and Refining Heterogeneous Graph Neural Networks}},
 year={2021},
 journal={arXiv preprint arXiv:2112.14936}
}

@article{sattler2020clustered,
 author={Sattler, Felix and Muller, Klaus-Robert and Samek, Wojciech},
 title={{Clustered Federated Learning: Model-Agnostic Distributed Multi-Task Optimization under Privacy Constraints}},
 year={2019},
 journal={arXiv preprint arXiv:1910.01991}
}

@article{li2022panm,
 author={Li, Zexi and Lu, Jiaxun and Luo, Shuang and Zhu, Didi and Shao, Yunfeng and Li, Yinchuan and Zhang, Zhimeng and Wang, Yongheng and Wu, Chao},
 title={{Towards Effective Clustered Federated Learning: A Peer-to-Peer Framework with Adaptive Neighbor Matching}},
 year={2022},
 journal={arXiv preprint arXiv:2203.12285}
}

@article{zhong2024spreadfgl,
 author={Zhong, Luying and Pi, Yueyang and Chen, Zheyi and Yu, Zhengxin and Miao, Wang and Chen, Xing and Min, Geyong},
 title={{SpreadFGL: Edge-Client Collaborative Federated Graph Learning with Adaptive Neighbor Generation}},
 year={2024},
 journal={arXiv preprint arXiv:2407.11085}
}

@article{harper2015movielens,
 author={Harper, F. Maxwell and Konstan, Joseph A.},
 title={{The MovieLens Datasets: History and Context}},
 year={2015},
 journal={ACM Transactions on Interactive Intelligent Systems},
 volume={5}, number={4}, pages={19:1--19:19}, doi={10.1145/2827872}
}

@article{yao2025fedhm,
 author={Yao, Dezhong and Pan, Weiqing and Shi, Yutao and O'Neill, Michael J. and Dai, Yiqiao and Wan, Yuhang and Zhao, Peilin and Jin, Hai and Sun, Lichao},
 title={{FedHM: Efficient Federated Learning for Heterogeneous Models via Low-Rank Factorization}},
 year={2025},
 journal={Artificial Intelligence},
 volume={344}, pages={104333}
}

@article{castiglia2024flexvfl,
 author={Castiglia, Timothy and Wang, Shiqiang and Patterson, Stacy},
 title={{Flexible Vertical Federated Learning With Heterogeneous Parties}},
 year={2024},
 journal={IEEE Transactions on Neural Networks and Learning Systems},
 volume={35}, number={12}, pages={17878--17892}
}

@article{wang2023vfedmh,
 author={Wang, Shuo and Gai, Keke and Yu, Jing and Zhu, Liehuang and Choo, Kim-Kwang Raymond and Xiao, Bin},
 title={{VFedMH: Vertical Federated Learning for Training Multiple Heterogeneous Models}},
 year={2023},
 journal={arXiv preprint arXiv:2310.13367}
}

@article{li2019fedmd,
 author={Li, Daliang and Wang, Junpu},
 title={{FedMD: Heterogenous Federated Learning via Model Distillation}},
 year={2019},
 journal={arXiv preprint arXiv:1910.03581}
}

@inproceedings{lin2020feddf,
 author={Lin, Tao and Kong, Lingjing and Stich, Sebastian U. and Jaggi, Martin},
 title={{Ensemble Distillation for Robust Model Fusion in Federated Learning}},
 year={2020},
 booktitle={Advances in Neural Information Processing Systems},
 volume={33}, pages={2351--2363}
}

@inproceedings{zhu2021fedgen,
 author={Zhu, Zhuangdi and Hong, Junyuan and Zhou, Jiayu},
 title={{Data-Free Knowledge Distillation for Heterogeneous Federated Learning}},
 year={2021},
 booktitle={Proceedings of the 38th International Conference on Machine Learning},
 pages={12878--12889}
}

@article{wolpert1992stacked,
 author={Wolpert, David H.},
 title={{Stacked Generalization}},
 year={1992},
 journal={Neural Networks},
 volume={5}, number={2}, pages={241--259}, doi={10.1016/S0893-6080(05)80023-1}
}

@inproceedings{caruana2004ensemble,
 author={Caruana, Rich and Niculescu-Mizil, Alexandru and Crew, Geoff and Ksikes, Alex},
 title={{Ensemble Selection from Libraries of Models}},
 year={2004},
 booktitle={Proceedings of the Twenty-First International Conference on Machine Learning},
 pages={18}
}

@article{jacobs1991moe,
 author={Jacobs, Robert A. and Jordan, Michael I. and Nowlan, Steven J. and Hinton, Geoffrey E.},
 title={{Adaptive Mixtures of Local Experts}},
 year={1991},
 journal={Neural Computation},
 volume={3}, number={1}, pages={79--87}, doi={10.1162/neco.1991.3.1.79}
}

@inproceedings{mendler2021collective,
 author={Mendler-D{\"u}nner, Celestine and Guo, Wenshuo and Bates, Stephen and Jordan, Michael I.},
 title={{Test-Time Collective Prediction}},
 year={2021},
 booktitle={Advances in Neural Information Processing Systems},
 volume={34}, url={https://papers.nips.cc/paper_files/paper/2021/hash/722caafb4825ef5d8670710fa29087cf-Abstract.html}
}

@inproceedings{fan2023consensus,
 author={Fan, Dongyang and Mendler-D{\"u}nner, Celestine and Jaggi, Martin},
 title={{Collaborative Learning via Prediction Consensus}},
 year={2023},
 booktitle={Advances in Neural Information Processing Systems},
 volume={36}, pages={1988--2009}, doi={10.52202/075280-0096}
}

@inproceedings{ma2023consensus,
 author={Ma, Tengfei and Hoang, Trong Nghia and Chen, Jie},
 title={{Federated Learning of Models Pre-Trained on Different Features with Consensus Graphs}},
 year={2023},
 booktitle={Proceedings of the Thirty-Ninth Conference on Uncertainty in Artificial Intelligence},
 volume={216}, series={Proceedings of Machine Learning Research}, pages={1336--1346}, publisher={PMLR}
}

@article{zhang2021survey,
  title={A survey on federated learning},
  author={Zhang, Chen and Xie, Yu and Bai, Hang and Yu, Bin and Li, Weihong and Gao, Yuan},
  journal={Knowledge-based systems},
  volume={216},
  pages={106775},
  year={2021},
  publisher={Elsevier}
}

@article{gao2026flower,
  title={Flower Hub: a reproducible benchmarking platform for federated learning in simulation and deployment},
  author={Gao, Yan and Naseri, Mohammad and Fernandez-Marques, Javier and Stripelis, Dimitris and Sani, Lorenzo and Eynard, Davide and Zhang, Fan and Jia, Hong and Dang, Ting and Emerson, DB and others},
  journal={arXiv preprint arXiv:2608.25114},
  year={2026}
}

@article{liang2026lfhe,
  title   = {{LFHE}: Local-First Heuristic Evolution for Bounded Local Topology Search in Decentralized Learning with Non-IID Data},
  author  = {Liang, Yin-Kuan and Gao, Yan and Long, Yang},
  journal = {arXiv preprint arXiv:2610.08176},
  year    = {2026},
  url     = {https://arxiv.org/abs/2610.08176}
}

@article{liang2026scaling,
  title   = {Population Scaling or Data Dilution? Dynamics of Local Topology Evolution in Decentralized Learning},
  author  = {Liang, Yin-Kuan and Gao, Yan and Long, Yang},
  journal = {arXiv preprint arXiv:2610.05476},
  year    = {2026},
  url     = {https://arxiv.org/abs/2610.05476}
}
